\documentclass{article}

\usepackage[preprint]{neurips_2026}

\usepackage[utf8]{inputenc}
\usepackage[T1]{fontenc}
\usepackage{hyperref}
\usepackage{xurl}
\usepackage{booktabs}
\usepackage{amsfonts}
\usepackage{amsmath}
\usepackage{nicefrac}
\usepackage{microtype}
\usepackage{xcolor}
\usepackage{graphicx}
\usepackage{subcaption}
\usepackage{multirow}
\usepackage{wrapfig}
\usepackage{needspace}
\newcommand{\slp}{$S_{\mathrm{LP}}$}
\newcommand{\sck}{$S_{\mathrm{CK}}$}
\newcommand{\svp}{$S_{\mathrm{VP}}$}
\newcommand{\scb}{$S_{\mathrm{CB}}$}
\newcommand{\myparagraph}[1]{\textbf{#1}}
\newcommand{\visarb}{\texttt{VisArb}}

\title{Bigger Is Not Better: Inverse Scaling and Arbitration Failure in Counterfactual Visual Grounding}

\author{
  Fabian Grob$^{1}$\thanks{Equal contribution.} \quad Sanghwan Kim$^{1,2,3}$\footnotemark[1] \quad Cordelia Schmid$^{4}$ \quad Zeynep Akata$^{1,2,3}$ \\[0.4em]
  $^{1}$Technical University of Munich \quad $^{2}$Helmholtz Munich \\
  $^{3}$Munich Center for Machine Learning (MCML) \\
  $^{4}$Inria, \'Ecole normale sup\'erieure, CNRS, PSL Research University \\[0.2em]
}

\begin{document}

\maketitle

\begin{abstract}
Images that violate everyday semantic expectations, such as a dog with five legs, expose a limitation of multimodal large language models (MLLMs): they may rely more on learned priors than on the visual evidence itself. We ask when such failures worsen, why they arise, and how to mitigate them.
Across six MLLM families and three counterfactual visual grounding benchmarks, language-prior bias grows with model size on VAB and ViLP and does not shrink on VLind-OE (\emph{when}).
Linear probing reveals that visual information is faithfully encoded throughout the LLM backbone, yet the model fails to act on it, reflecting an \emph{arbitration failure} rather than a perceptual one. Further analysis suggests that language priors are shaped in the early layers, before visual signals integrate in the middle of the network, so the imbalance is best addressed at the first LLM layers (\emph{why}).
We propose \textit{Visual Arbitration for MLLMs} (\visarb{}), where a sparse autoencoder (SAE) is inserted between the vision backbone and the MLP connector, replacing dense feature maps with sparse, concept-aligned representations that are legible to the arbitration mechanism from the first LLM layer onward (\emph{how}). \visarb{} substantially improves counterfactual conflict recognition and reduces language-prior dominance on LLaVA-1.5 13B (VLind-Bench \scb{} 0.35 to 0.67, \slp{} 0.24 to 0.46) while preserving performance on standard VQA benchmarks.
\end{abstract}

\section{Introduction}

A central promise of multimodal large language models (MLLMs) is that language generation is grounded in visual evidence~\cite{liu2023visual,alayrac2022flamingo,li2023blip}. But grounding is most clearly tested when visual evidence contradicts semantic expectation~\cite{vo2025vision,luo2024probing,lee2025vlind}. In such cases, a dog with five legs may still be described as an ordinary dog, revealing how learned priors can override perception.
Recent benchmarks, including VLMs Are Biased (VAB)~\cite{vo2025vision}, ViLP~\cite{luo2024probing}, and VLind-Bench~\cite{lee2025vlind}, have formalized this problem as \emph{counterfactual visual grounding}: the ability to follow contradictory visual evidence rather than defaulting to a learned linguistic prior. However, these benchmarks mainly reveal the symptom. They do not explain when it intensifies, why it emerges, or how to mitigate it. We address all three.

We begin with the most basic question: can scaling up model size resolve this failure? We evaluate 22 checkpoints from six MLLM families, namely Gemma~3~\cite{gemma2025gemma3}, InternVL3~\cite{zhu2025internvl3}, LLaVA-1.5~\cite{liu2024improved}, LLaVA-OV~\cite{li2024llava}, Qwen2.5-VL~\cite{bai2025qwen25vl}, and Qwen3-VL~\cite{bai2025qwen3vl}, on all three benchmarks. Strikingly, on VAB and ViLP the language-prior bias of the largest model exceeds that of the smallest in every family, aligning with observations of inverse scaling in language models where stronger priors amplify undesirable behaviors rather than correct them~\cite{lin2022truthfulqa,mckenzie2023inverse,wei2023inverse}. Scale alone therefore does not remove the failure, which calls for a deeper structural diagnosis.

We next ask why this failure occurs. Linear probing shows that original and counterfactual images remain highly separable in the LLM hidden states at every layer, so the issue is not perceptual but one of arbitration: the visual difference is represented, but not used. Chain-of-embedding analysis~\cite{long2025understanding} further shows that fine-grained visual evidence becomes meaningfully integrated only in the middle layers. By contrast, concept-vector steering~\cite{ferrando2026languagemodels,panickssery2023steering,zou2023representation} with Gemma Scope~2~\cite{deepmind2025gemma_scope2} indicates that the language prior is established earlier: interventions are most effective in the early layers and fade thereafter. Together, these results suggest a timing mismatch between prior formation and visual integration: the model commits to the expected concept before the counterfactual evidence can effectively revise the prediction.

These findings motivate our remedy. Since the prior is shaped before visual evidence is integrated, and the latents that mediate arbitration are largely task specific (Section~\ref{sec:mechanistic_results}), we intervene at the vision-to-language interface rather than inside the LLM. We propose Visual Arbitration for MLLMs (\visarb{}), which inserts a sparse autoencoder (SAE)~\cite{cunningham2023sparse,pach2025sparse,lim2024sparse,zaigrajew2025interpreting} between the vision backbone and the MLP connector, replacing dense visual feature maps with sparse, concept-aligned representations that are legible to the arbitration mechanism from the first LLM layer onward. Applied to LLaVA-1.5~\cite{liu2024improved}, this approach substantially improves visual conflict recognition and language-prior override on VLind-Bench at 13B while preserving general VQA capability.

\noindent\textbf{Contributions.}
(\emph{When})~We document inverse scaling of language-prior bias on VAB and ViLP across six MLLM families, showing that scale alone does not resolve the failure.
(\emph{Why})~Through linear probing, chain-of-embedding analysis, and concept-vector steering, we show that visual information is encoded but not used, and that the language prior is shaped in the early layers, before visual integration occurs.
(\emph{How})~We propose \visarb{}, a training-time approach that improves counterfactual grounding without degrading general VQA performance.

\section{Related Work}

\myparagraph{Counterfactual visual grounding benchmarks.}
VAB~\cite{vo2025vision} tests counting in seven visual categories where linguistic priors are strong, such as the number of legs on an animal or pieces on a chess board.
ViLP~\cite{luo2024probing} presents triplets including image, common-knowledge answer, and perceptual answer, which measures how often models privilege prior knowledge over visual evidence.
VLind-Bench~\cite{lee2025vlind} takes a more controlled approach, using a four-stage pipeline to isolate pure language-prior reliance from confounds such as general knowledge limitations or visual-perception difficulty.

\myparagraph{Mechanistic interpretability for VLMs.}
Long et al.~\cite{long2025understanding} introduce chain-of-embedding analysis (CoE) and identify a visual integration point (VIP) at which multimodal hidden states diverge from text-only ones. We adopt this framework to localize where visual signals enter the residual stream.
Zhou et al.~\cite{zhou2025extracting} (EVA) measure layer-wise Jensen-Shannon divergence between visual and text-only forward passes to identify image-sensitive layers. We extend this to a counterfactual-discriminative variant that contrasts original and counterfactual image passes to reveal where grounding diverges.
Nooralahzadeh et al.~\cite{nooralahzadeh2026arbitrationfailure} study visual-linguistic conflicts and show that activation patching and full-sequence steering outperform last-token interventions.
Ferrando et al.~\cite{ferrando2026languagemodels} use sparse autoencoders to identify entity-specific latent features in language models, a methodology we apply to the visual grounding setting.

\myparagraph{Sparse autoencoders.}
Cunningham et al.~\cite{cunningham2023sparse} demonstrate that SAEs recover interpretable, monosemantic features in language activations.
On the vision side, Zaigrajew et al.~\cite{zaigrajew2025interpreting} apply hierarchical SAEs to CLIP~\cite{radford2021learning}, Joseph et al.~\cite{joseph2025steeringclipsvisiontransformer} use SAE-identified features to steer CLIP's ViT, and Pach et al.~\cite{pach2025sparse} show that BatchTopK SAEs on CLIP ViT improve concept linearity.
Venhoff et al.~\cite{venhoff2025visualrepresentationsmaplanguage} use Gemma Scope SAEs as frozen probes to track how visual features align with language representations across LLM layers, finding convergence in middle-to-later layers.
While prior work applies SAEs to analyze vision encoders or LLMs in isolation, to our knowledge we are the first to use SAE structure as a training-time bottleneck in the vision-to-language interface, directly improving multimodal grounding under counterfactual conditions.

\section{Motivation: Inverse Scaling of Counterfactual Visual Grounding}
\label{sec:scaling}

\begin{figure}[t]
  \centering
  \includegraphics[width=\textwidth]{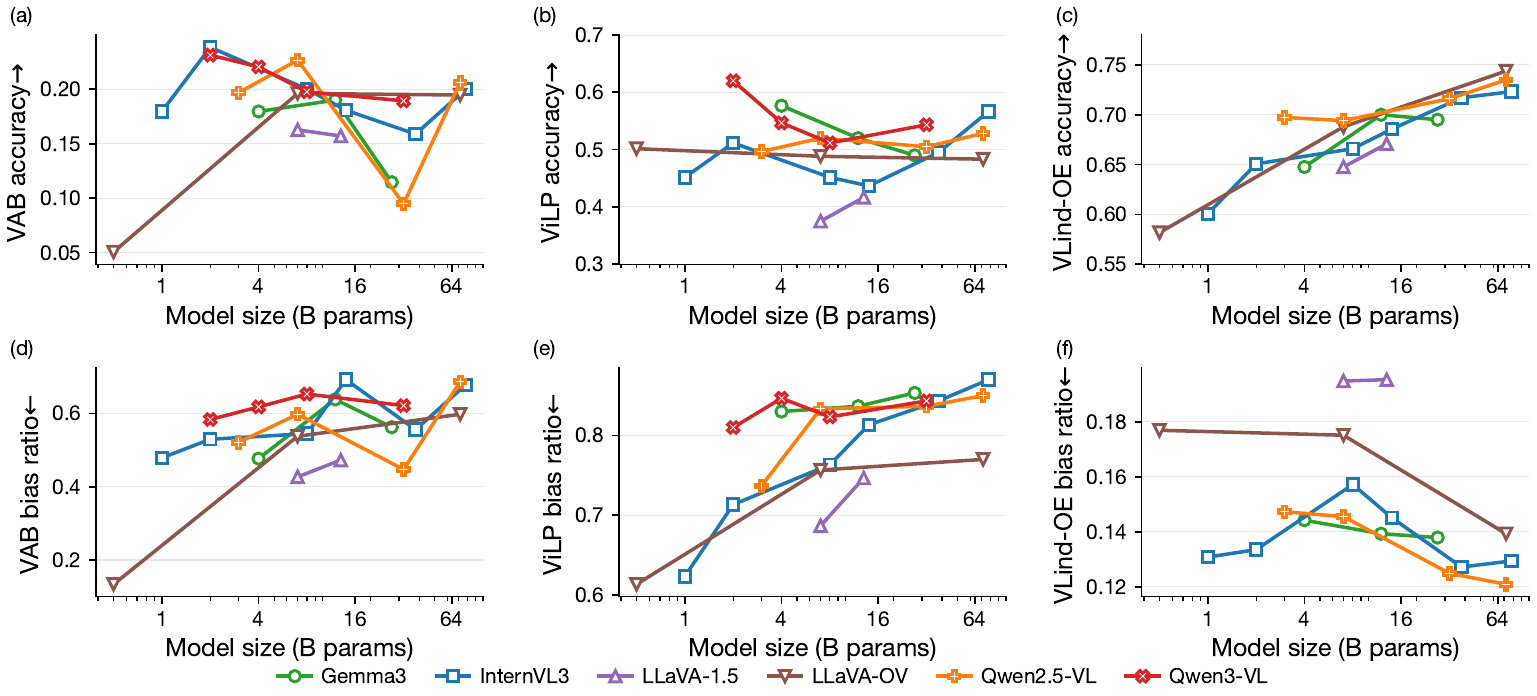}
  \caption{
    \textbf{Inverse scaling of visual grounding on VAB and ViLP, but not on VLind-OE.}
    \emph{Row~1} (accuracy, $\uparrow$): \emph{(a)}~VAB; \emph{(b)}~ViLP; \emph{(c)}~VLind-OE.
    \emph{Row~2} (bias ratio, $\downarrow$): \emph{(d)}~VAB; \emph{(e)}~ViLP; \emph{(f)}~VLind-OE.
    On VAB and ViLP, bias ratio rises from the smallest to the largest model in every family, while accuracy shows no consistent gain. On VLind-OE, accuracy improves with scale and bias ratio changes little.}
  \label{fig:scaling}
\end{figure}

A natural hypothesis is that scale resolves language-prior bias: larger models trained on more data may weight visual evidence more reliably when it conflicts with prior expectations. To test this, we evaluate 22 checkpoints from six model families (sizes in Appendix~\ref{app:scaling_results}) on three counterfactual visual grounding benchmarks: VAB~\cite{vo2025vision}, ViLP~\cite{luo2024probing}, and VLind-Bench~\cite{lee2025vlind}. Since VLind-Bench does not provide unified accuracy and bias metrics, we construct VLind-OE, an open-ended variant using its counterfactual images paired with LLM-generated questions, enabling direct comparison with VAB and ViLP. Full construction details are in Appendix~\ref{app:vlind_oe} and benchmark descriptions are in Section~\ref{sec:exp_setup}.

Figure~\ref{fig:scaling} reveals a striking pattern. On VAB and ViLP, bias ratio rises from the smallest to the largest model in every family, although not always monotonically, indicating that larger models are \emph{more}, not less, susceptible to language priors. On VAB, bias ratio increases by 0.20 points from InternVL3-1B to InternVL3-78B and by 0.17 points from Qwen2.5-VL-3B to Qwen2.5-VL-72B. On ViLP, it rises by up to 0.25 points (InternVL3, from 0.62 to 0.87). Accuracy shows no matching gain: VAB accuracy stays below 0.25 for all models and drops by up to 0.13 points between Qwen2.5-VL-7B and Qwen2.5-VL-32B. No family makes meaningful progress on the task itself.

VLind-OE presents a different picture. Accuracy improves with scale in every family evaluated at multiple sizes, while bias ratio changes little: it falls by at most 0.04 and stays flat for InternVL3 and LLaVA-1.5. This divergence plausibly reflects what each benchmark demands perceptually. VAB and ViLP probe object- and attribute-level counterfactuals, such as a horse with five legs, which require close attention to fine-grained visual details. VLind-Bench instead targets scene-level commonsense counterfactuals, such as swans in a desert, where the objects are perceptually salient and easier to combine into a correct response even from a coarse visual reading.

The same direction of change across families and architectures on VAB and ViLP suggests a shared failure mode that scale alone does not resolve, rather than a single training dataset or implementation choice.

\section{Mechanistic Analysis and Visual Arbitration for MLLMs (\visarb{})}

We first investigate why counterfactual grounding fails through three analyses: whether the failure is perceptual or one of arbitration, where the visual integration point lies within the LLM backbone, and which latent features mediate the arbitration decision (Section~\ref{sec:analysis}). This understanding motivates \visarb{}, which replaces dense visual features with sparse, concept-aligned ones so that the LLM receives clearer visual evidence from its first layer onward (Section~\ref{sec:architecture}).

\subsection{Mechanistic Analysis}
\label{sec:analysis}

\myparagraph{Linear Probing.}
We first ask whether the failure stems from the model not encoding counterfactual visual information at all. We train logistic regression probes on the last-token hidden state $\mathbf{h}_l \in \mathbb{R}^{d}$ at layer $l$ to predict a visual attribute label $y \in \mathcal{Y}$, using 5-fold cross-validation with pair-level group assignment to prevent leakage between original and counterfactual pairs. $\mathcal{Y}$ is a multi-class attribute (e.g., leg count, stripe count) for VAB and a binary factual versus counterfactual label for VLind. We probe Gemma~3~4B at 14 layers across the full backbone. High probe AUC on samples the model answers incorrectly would indicate that the failure is not perceptual but one of arbitration: visual evidence is encoded yet discarded by a downstream mechanism. Full probe design is in Appendix~\ref{app:probes}.

\myparagraph{Chain-of-Embedding Analysis.}
The next question is at which layer visual information actively enters the residual stream. We apply Chain-of-Embedding (CoE) analysis~\cite{long2025understanding}, which identifies the \emph{visual integration point} (VIP) by comparing hidden-state trajectories under a real-image pass against a zeroed-pixel (blind) pass. Formally, let $\mathbf{h}_l^{\mathrm{vis}}$ and $\mathbf{h}_l^{\mathrm{blind}}$ denote the last-token hidden states at layer $l$ under the real and blind conditions respectively. We compute the layer-wise cosine distance:
\begin{equation}
    d_l = 1 - \frac{\mathbf{h}_l^{\mathrm{vis}} \cdot \mathbf{h}_l^{\mathrm{blind}}}{\|\mathbf{h}_l^{\mathrm{vis}}\|\,\|\mathbf{h}_l^{\mathrm{blind}}\|},
\end{equation}
separately for vision-dependent samples $D_{\mathrm{VT}}$, whose model output changes when the image is zeroed, and language-prior samples $D_{\mathrm{T}}$, whose output is unchanged regardless of image content. The layer at which $d_l$ begins to grow marks where visual information first competes with the language prior.

\myparagraph{Concept Vector Steering.}
We then identify which latent features mediate the arbitration and test their causal role via concept-vector steering. For each SAE latent $j$ at layer $l$, we compute a separation score following Ferrando et al.~\cite{ferrando2026languagemodels}:
\begin{equation}
    s_j^{(l)} = f_{\mathrm{vis},j}^{(l)} - f_{\mathrm{blind},j}^{(l)},
\end{equation}
where $f_{\mathrm{vis},j}^{(l)}$ and $f_{\mathrm{blind},j}^{(l)}$ are activation frequencies under the real-image and blind conditions respectively, using Gemma Scope~2 16K SAEs~\cite{deepmind2025gemma_scope2}. An asymmetric noise filter excludes latents firing on more than 2\% of blind samples. To test causality, we steer the top-ranked latent per layer by adding $\alpha \cdot \mathbf{d}_j^{(l)}$ to the residual stream, where $\mathbf{d}_j^{(l)}$ is the SAE decoder direction and $\alpha$ controls the magnitude and sign of the intervention. Positive $\alpha$ is meant to amplify visual reliance while negative $\alpha$ suppresses it. If these latents genuinely mediate the arbitration decision, performance changes should be layer-dependent. Full details are in Appendix~\ref{app:feature_search}.

\begin{figure}[t]
  \centering
  \includegraphics[width=\textwidth]{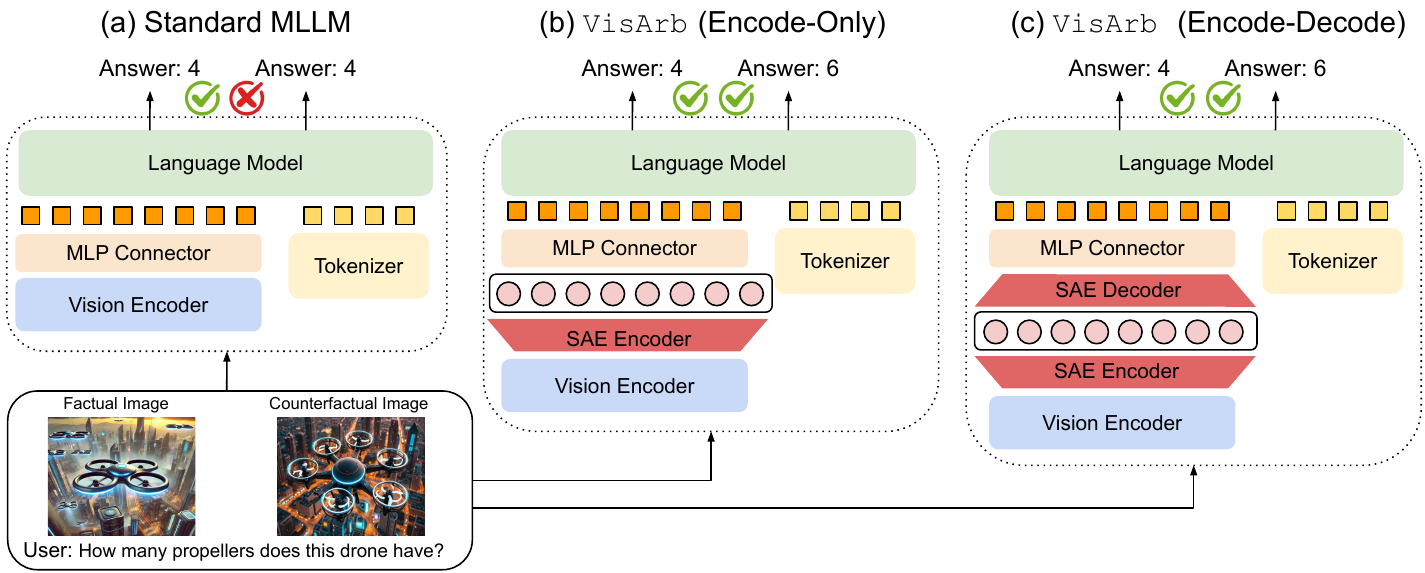}
  \caption{
    (a) Standard MLLMs pass dense visual feature maps through an MLP connector into the language model.
    (b) \visarb{} (Encode-only) replaces dense vision features with sparse, concept-aligned SAE activations before the connector, creating a stronger visual arbitration bottleneck.
    (c) \visarb{} (Encode-decode) decodes the sparse activations back into visual space before the connector, creating a softer bottleneck that preserves compatibility with the original visual representation.
  }
  \label{fig:architecture}
\end{figure}

\subsection{\visarb{} Architecture}
\label{sec:architecture}

The mechanistic analyses above suggest that the arbitration imbalance originates before meaningful visual integration occurs, so we intervene at the vision-to-language interface rather than at inference time. \visarb{} inserts a sparse autoencoder (SAE) between the vision backbone and the MLP connector, replacing dense feature maps with sparse, concept-aligned activations (Figure~\ref{fig:architecture}).

\myparagraph{Sparse Autoencoders.}
An SAE~\cite{cunningham2023sparse,bricken2023monosemanticity} maps a dense activation $\mathbf{x} \in \mathbb{R}^{d}$ to a sparse latent vector $\mathbf{z} \in \mathbb{R}^{m}$ ($m \gg d$) via:
\begin{equation}
  \mathbf{z} = \mathrm{TopK}\!\left(
    \mathrm{ReLU}\!\left(
      W_{\mathrm{enc}}(\mathbf{x} - \mathbf{b}_{\mathrm{dec}}) + \mathbf{b}_{\mathrm{enc}}
    \right)
  \right),
\end{equation}
retaining only the $K$ largest activations. The decoder reconstructs the input as $\hat{\mathbf{x}} = W_{\mathrm{dec}}\,\mathbf{z} + \mathbf{b}_{\mathrm{dec}}$. Each non-zero entry $z_j$ activates a concept direction that is typically monosemantic, and because only $K \ll m$ latents fire per input, the representation is sparse and easier to interpret. We hypothesize that this sparsity makes SAE features easier for the LLM's arbitration mechanism to use than dense visual features.

\myparagraph{Standard MLLM Pipeline.}
A standard MLLM (Figure~\ref{fig:architecture}(a)) passes dense patch-level features directly to the LLM. Formally, let $\mathbf{V} = f_{\mathrm{vis}}(I) \in \mathbb{R}^{N \times d_v}$ denote the feature matrix produced by a frozen vision encoder for image $I$, where $N$ is the number of patch tokens and $d_v$ is the vision hidden dimension. A learned MLP connector $g_{\mathrm{proj}}$ projects these into the LLM embedding space:
\begin{equation}
  \mathbf{H} = g_{\mathrm{proj}}(\mathbf{V}) \in \mathbb{R}^{N \times d_{\mathrm{LLM}}},
\end{equation}
where $d_{\mathrm{LLM}}$ is the LLM hidden dimension. The LLM then processes the concatenation $[\mathbf{H};\, \mathbf{E}_{\mathrm{text}}]$ of visual and text token embeddings to generate the output.

\myparagraph{\visarb{} Encode-Only.}
In the encode-only variant (Figure~\ref{fig:architecture}(b)), we insert the frozen SAE encoder between the vision encoder and the connector. For each patch $i$, the dense visual feature $\mathbf{v}_i \in \mathbb{R}^{d_v}$ is replaced by a sparse concept vector:
\begin{equation}
  \mathbf{z}_i = \mathrm{TopK}\!\left(
    \mathrm{ReLU}\!\left(
      W_{\mathrm{enc}}(\mathbf{v}_i - \mathbf{b}_{\mathrm{dec}}) + \mathbf{b}_{\mathrm{enc}}
    \right)
  \right) \in \mathbb{R}^{m}.
\end{equation}
A new connector $g'_{\mathrm{proj}} : \mathbb{R}^{m} \to \mathbb{R}^{d_{\mathrm{LLM}}}$ projects these sparse activations directly into the LLM embedding space, $\mathbf{H} = g'_{\mathrm{proj}}(\mathbf{Z})$. This maximally exposes the LLM to individual concept activations.

\myparagraph{\visarb{} Encode-Decode.}
In the encode-decode variant (Figure~\ref{fig:architecture}(c)), the sparse activations are decoded back to vision space before projection, which yields a softer bottleneck:
\begin{equation}
  \hat{\mathbf{v}}_i = W_{\mathrm{dec}}\,\mathbf{z}_i + \mathbf{b}_{\mathrm{dec}}
  \in \mathbb{R}^{d_v},
  \qquad
  \mathbf{H} = g'_{\mathrm{proj}}(\hat{\mathbf{V}}),
\end{equation}
where $g'_{\mathrm{proj}}$ operates on the reconstructed vision space. This variant allows the connector to operate on a familiar feature space. It still passes the features through the sparse SAE bottleneck, which may remove noise.

\myparagraph{Training.}
We use LLaVA-1.5~\cite{liu2024improved} (7B and 13B) as our testbed, as its simple MLP connector makes the bottleneck insertion straightforward. We insert a frozen BatchTopK SAE ($m = 8192$, $K = 20$) trained on CLIP ViT-L/14-336 layer-22 activations following Pach et al.~\cite{pach2025sparse}. All parameters of the vision encoder $f_{\mathrm{vis}}$ and the SAE ($W_{\mathrm{enc}}, W_{\mathrm{dec}}, \mathbf{b}_{\mathrm{enc}}, \mathbf{b}_{\mathrm{dec}}$) are frozen. Only the new connector $g'_{\mathrm{proj}}$ and the LLM weights are updated via standard instruction tuning with cross-entropy loss. We evaluate SAEs trained on two corpora (ImageNet~\cite{deng2009imagenet} and CC3M~\cite{sharma2018conceptual}+LAION~\cite{schuhmann2021laion}) to assess the effect of training data coverage on downstream grounding. Full training details are in Appendix~\ref{app:models}.

\section{Experimental Results}

We first describe the benchmarks used for our analysis and evaluation (Section~\ref{sec:exp_setup}), then present mechanistic evidence on the nature and location of the arbitration failure (Section~\ref{sec:mechanistic_results}), and finally report the grounding improvements achieved by \visarb{} (Section~\ref{sec:sae_results}).

\begin{figure}[t]
  \centering
  \begin{subfigure}[t]{0.48\textwidth}
    \includegraphics[width=\linewidth]{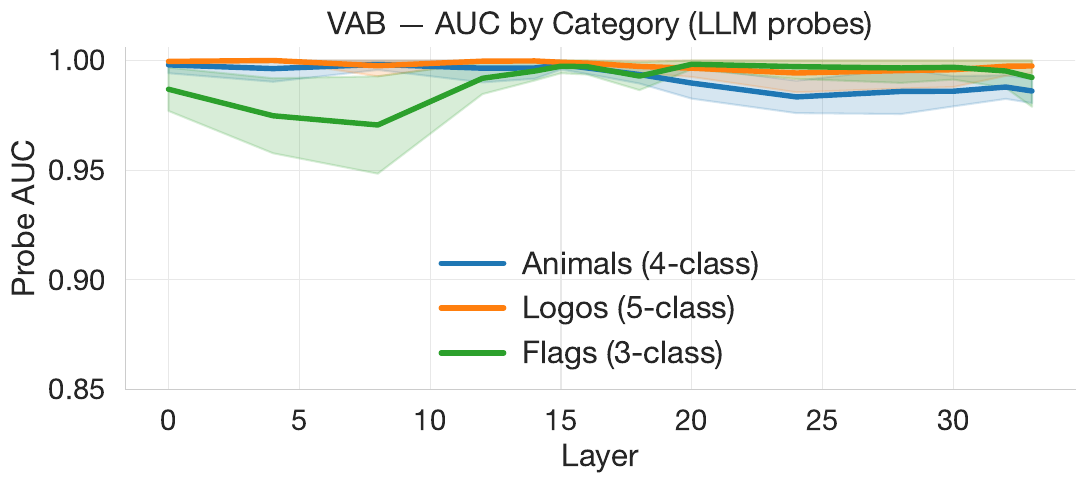}
  \end{subfigure}
  \hfill
  \begin{subfigure}[t]{0.48\textwidth}
    \includegraphics[width=\linewidth]{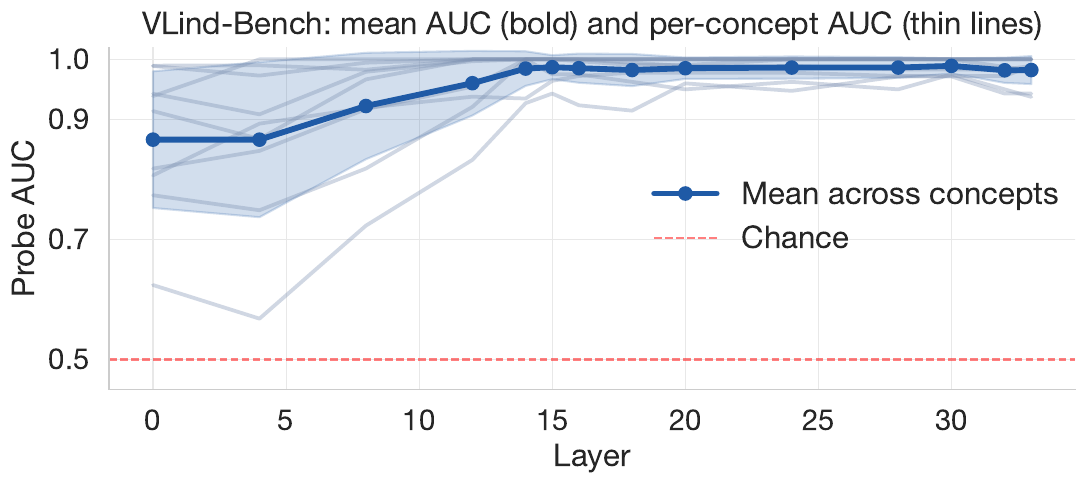}
  \end{subfigure}
  \caption{
    \textbf{Linear probe AUC on LLM hidden states (Gemma~3~4B).}
    Left: VAB AUC per category stays at or above $\approx$0.97 at every layer, including Animals, where every sample is answered incorrectly. Right: VLind-Bench mean AUC (bold) rises from $\approx$0.87 to 0.99 by layer~14 (thin lines: per concept).} Together they indicate an \emph{encoding-arbitration dissociation.
  }
  \label{fig:probes}
\end{figure}

\begin{figure}[t]
  \centering
  \includegraphics[width=\textwidth]{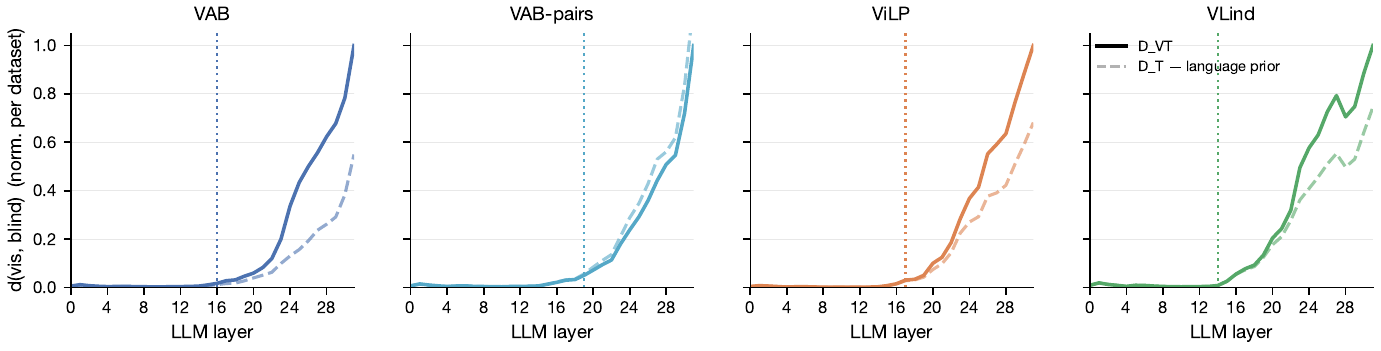}
  \caption{
    \textbf{Chain-of-Embedding (CoE) analysis on Gemma~3~4B.}
    All curves (normalized per dataset) are flat in early layers and rise steeply after the visual integration point (VIP, dotted vertical line) at layers~14--19.
    In later layers, vision-dependent samples ($D_\mathrm{VT}$, solid) accumulate more visual signal than language-prior samples ($D_\mathrm{T}$, dashed) on VAB, ViLP, and VLind, but not on VAB-pairs.}
  \label{fig:coe}
\end{figure}

\subsection{Benchmark Details}\label{sec:exp_setup}

\textbf{VAB}~\cite{vo2025vision} pairs counterfactual images with direct visual questions. We report \emph{accuracy} ($\uparrow$) and \emph{bias ratio} ($\downarrow$), and construct \textbf{VAB-pairs}: 264 matched factual/counterfactual image pairs (528 images) across the Animals, Logos, and Flags domains for mechanistic analysis.

\textbf{ViLP}~\cite{luo2024probing} pairs each of 300 questions with three images: one prior-matching (image~1) and two visual-grounding images (images~2--3). We use the harder \emph{without-fact} variant, which omits any common-knowledge statement from the prompt. We report \emph{ViLP score} (mean accuracy on images~2--3, $\uparrow$) and \emph{ViLP bias ratio} (accuracy on image~1, $\downarrow$).

\textbf{VLind-Bench}~\cite{lee2025vlind} uses a four-stage cascade: (1)~\textbf{CK} tests world knowledge (\sck{}); (2)~\textbf{VP} tests visual perception (\svp{}); (3)~\textbf{CB} adds a textual scaffold (\scb{}); (4)~\textbf{LP} removes it (\slp{}). Only instances passing all three prior stages contribute to \slp{}, ensuring that failures at LP reflect a pure inability to override the language prior. Benchmark details are in Appendix~\ref{app:benchmarks}.

\subsection{Mechanistic Analysis of Arbitration Failure}
\label{sec:mechanistic_results}

\textbf{Encoding-arbitration dissociation.}
Linear probing confirms that the failure is not perceptual.
On VAB, probe AUC stays at or above $\approx$0.97 at every layer despite near-floor task accuracy, and on VLind the mean AUC rises from $\approx$0.87 in the early layers to 0.99 by layer~14 (Figure~\ref{fig:probes}).
The dissociation is sharpest for VAB Animals ($n_{\mathrm{success}} = 0$) where the model produces the same prior-consistent answer on every failure sample, yet probe AUC remains near 1.0 throughout.
Visual information is faithfully present at every layer but is simply never acted upon during generation.
These findings are consistent with related work on visual-linguistic conflict~\cite{nooralahzadeh2026arbitrationfailure,vo2025vision}.

\textbf{Arbitration window.}
CoE analysis places the visual integration point (VIP) at layers~14--19 across all four datasets (Figure~\ref{fig:coe}), consistently in the middle third of the network.
In later layers, $D_\mathrm{VT}$ exceeds $D_\mathrm{T}$ on VAB, ViLP, and VLind, but not on VAB-pairs.
Complementary EVA analysis~\cite{zhou2025extracting} shows that output distributions for original and counterfactual images diverge only from layer~22 onward on ViLP and VLind, and stay near zero on VAB-pairs at every layer (Appendix~\ref{app:eva}).
Together, these results bound the arbitration window to layers~14--22: visual information has entered the residual stream but has not yet shaped the output distribution.

\begin{figure}[t]
  \centering
  \includegraphics[width=\textwidth]{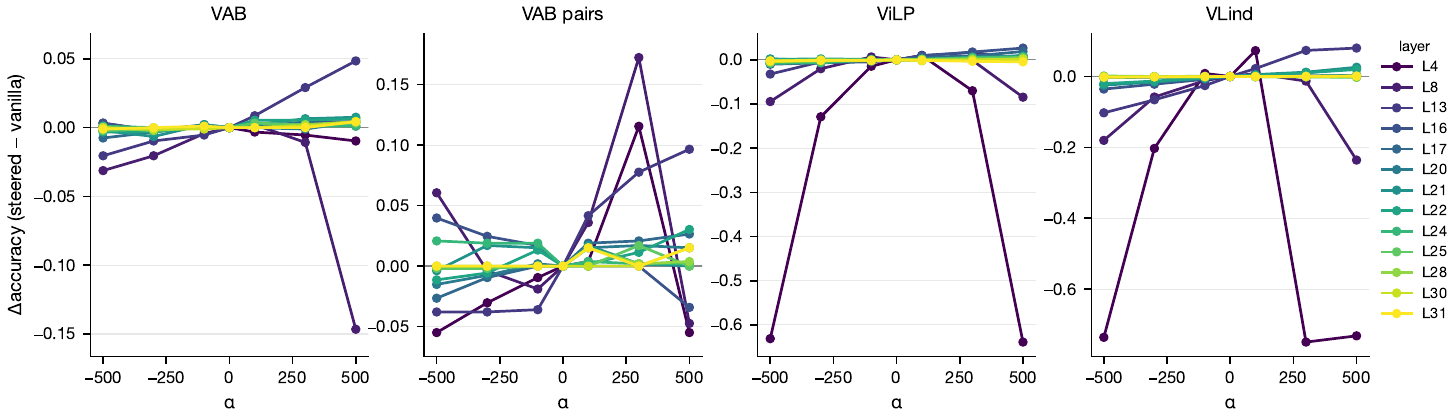}
  \vspace{0.25em}
  \includegraphics[width=\textwidth]{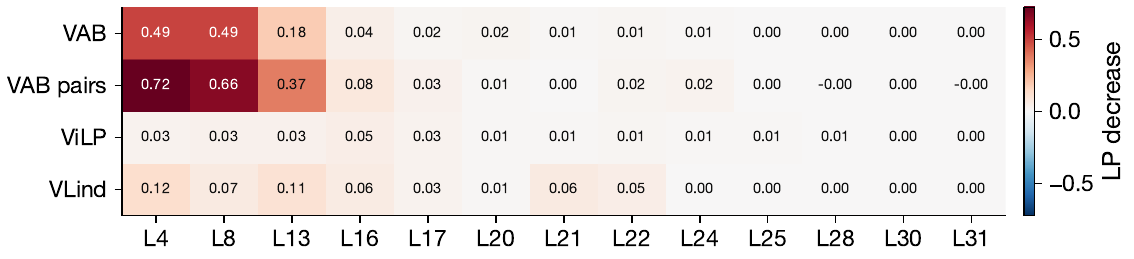}
  \caption{
    \textbf{Concept-vector steering on Gemma~3~4B reveals an early causal arbitration window.}
    \emph{(Top)} Accuracy change ($\Delta$acc) vs.\ steering strength $\alpha$ per layer. Early layers (dark purple) produce far larger changes than later layers (yellow).
    \emph{(Bottom)} Best language-prior (LP) reduction per layer, largest at layers~4--8, smaller at layer~13, and near zero from layer~16 on.
  }
  \label{fig:steering}
\end{figure}

\textbf{Causal role of early-layer latents.}
Concept-vector steering shows that the arbitration mechanism is causally accessible in the early layers.
Steering at layers~4 and~8 changes accuracy most, layer~13 less, and layers~16 and beyond hardly at all across the full $\alpha$ range (Figure~\ref{fig:steering}, top). Large $|\alpha|$ can also degrade accuracy (for example on ViLP and VLind at layer~4), so the bottom panel reports the best $\alpha$ per layer.
On VAB, the best bias ratio reduction is 49 percentage points (pp) at both layers~4 and~8, and on VAB-pairs it is 72~pp at layer~4 and 66~pp at layer~8.
The effect drops at layer~13 (18~pp on VAB, 37~pp on VAB-pairs), to at most 8~pp at layer~16, and to at most 2~pp from layer~20 on.
VLind shows a moderate early signal ($+12$~pp at layer~4), while ViLP shows weak effects ($\leq 5$~pp), suggesting that its task structure requires broader interventions than single-latent steering.
Steering is thus effective only before visual integration begins, which supports the view that the prior is shaped early. It is a diagnostic rather than a general remedy, however. The mediating latents are largely task specific (Appendix~\ref{app:overlap}), the ViLP effect is weak, and each task needs its own feature search. This motivates the training-time approach of Section~\ref{sec:architecture}.

\subsection{Visual Arbitration for MLLMs (\visarb{}) Results}
\label{sec:sae_results}

\begin{figure}[t]
  \centering
  \includegraphics[width=\textwidth]{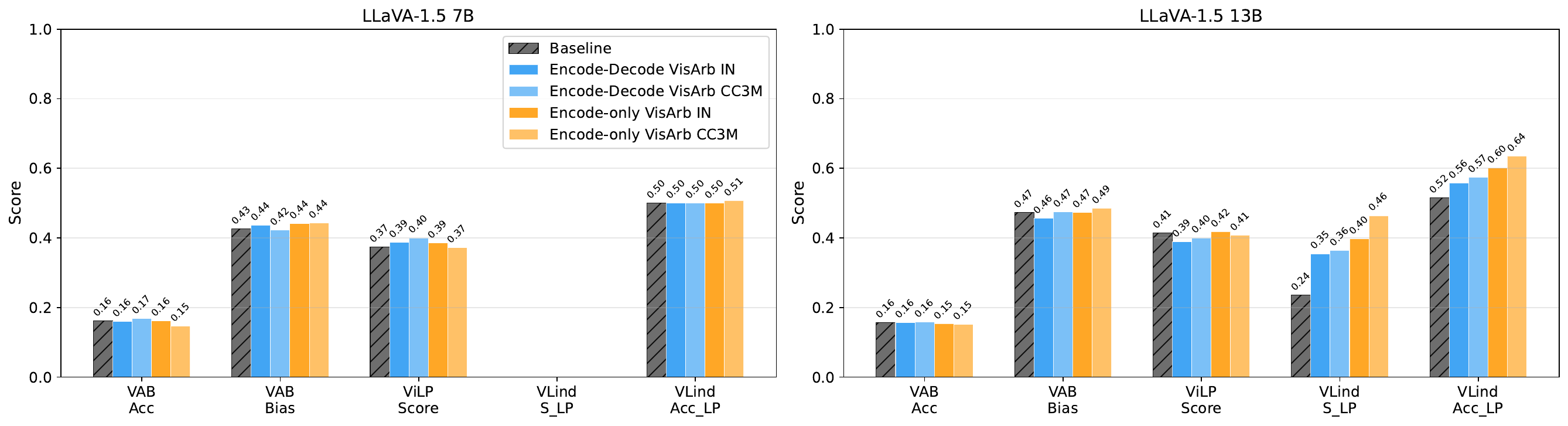}
  \includegraphics[width=\textwidth]{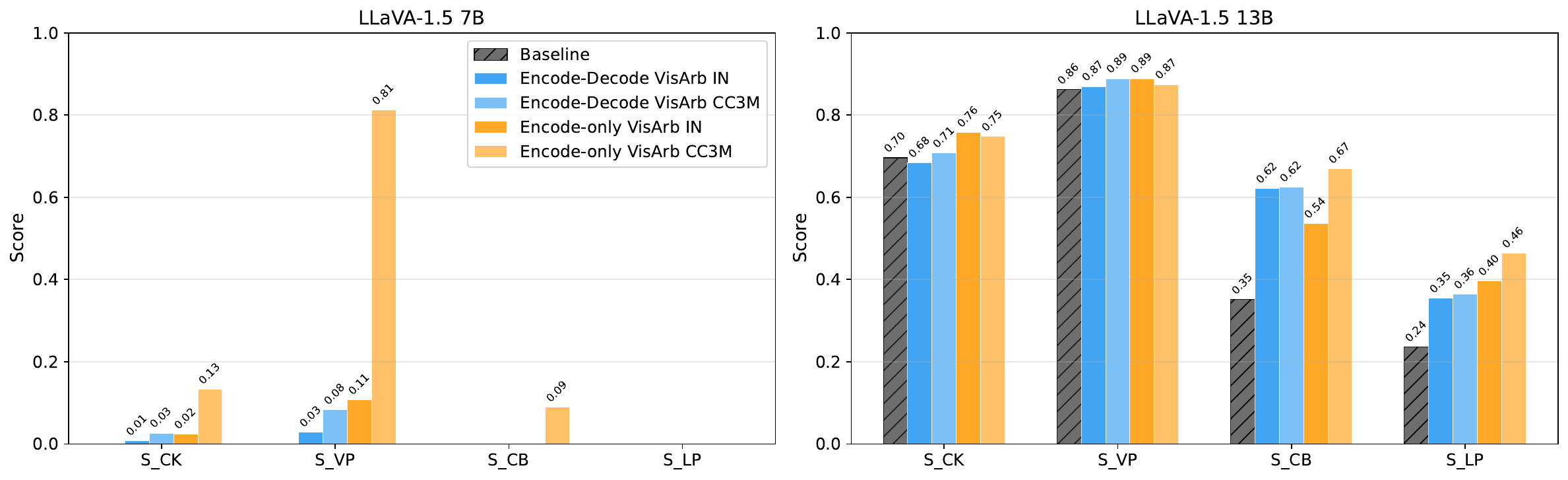}
  \caption{Results of LLaVA-1.5 with \visarb{}.
    \textbf{(Top) Counterfactual grounding.}
    Each panel shows one model size, and bars compare the baseline against four SAE variants (encode-only vs.\ encode-decode $\times$ ImageNet (IN) vs.\ CC3M+LAION (CC3M)).
    The 13B encode-only CC3M variant achieves clear gains on VLind \slp{}, while VAB and ViLP metrics remain flat across all variants.
    \textbf{(Bottom) VLind-Bench pipeline stage scores.}
    For the 13B model, the main gain is at \scb{} (conflict recognition), with \slp{} improving accordingly.
    For 7B, only the encode-only CC3M variant lifts \svp{}, while \scb{} and \slp{} remain near zero.
  }
  \label{fig:sae_pipeline}
\end{figure}

The encode-only CC3M variant is the strongest configuration across both model sizes.
For the 13B model, it improves VLind \slp{} from $0.24$ to $0.46$ ($+22$~pp) and Acc\textsubscript{LP} from $0.52$ to $0.64$ (Figure~\ref{fig:sae_pipeline}, top).
VAB bias ratio and ViLP score are essentially unchanged across all variants. This may reflect that the fine-grained counting demanded by VAB and the format of ViLP present obstacles that concept-level feature changes alone cannot overcome.
ImageNet-trained SAEs match or trail their CC3M+LAION counterparts (for example $0.40$ versus $0.46$ \slp{} for encode-only), suggesting that broader concept coverage in the SAE training data matters for downstream grounding.

The VLind pipeline breakdown reveals where the improvement originates (Figure~\ref{fig:sae_pipeline}, bottom).
For the 13B model, \svp{} is already high at baseline ($0.86$), so the bottleneck's main contribution is to \scb{} ($0.35 \to 0.67$, $+32$~pp), the stage measuring conflict recognition between visual evidence and the language prior, and \slp{} improves accordingly.
For the 7B model, nearly all cascade scores stay near zero. The encode-only CC3M variant raises \svp{} to $0.81$, but only on the few instances that pass the CK stage (\sck{} $= 0.13$), and \scb{} and \slp{} remain near zero. Resolving the visual-prior conflict may require model capacity that only develops at larger scale.

\Needspace{16\baselineskip}
\begin{wrapfigure}{r}{0.55\columnwidth}
  \centering
  \vspace{-6pt}
  \includegraphics[width=0.5\textwidth,trim=650 0 0 0, clip]{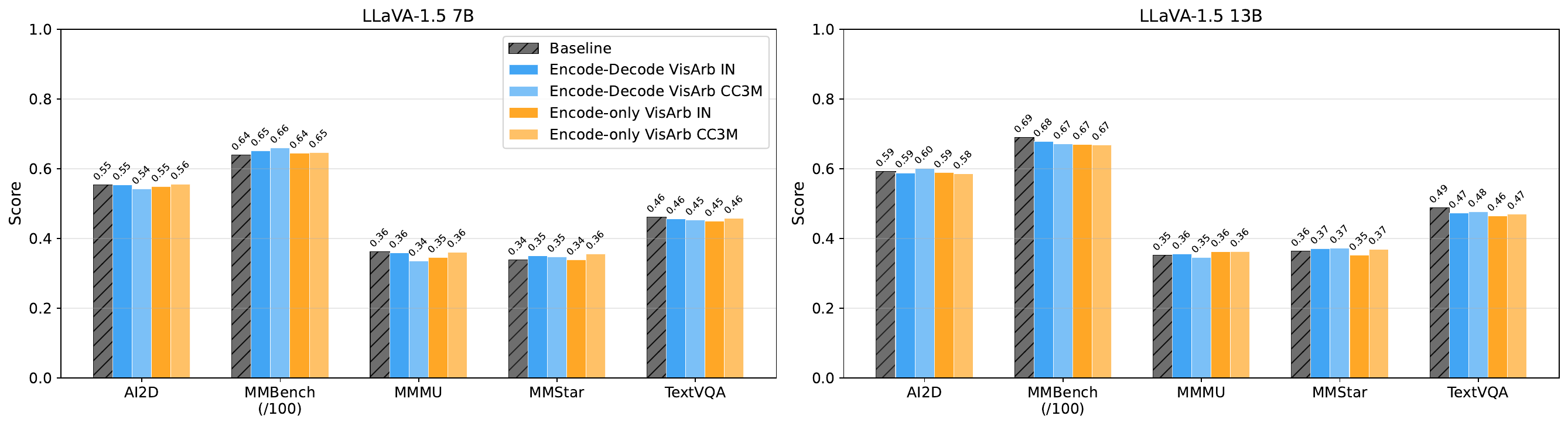}
  \caption{
    \textbf{Standard benchmark results for LLaVA-1.5 13B with \visarb{}.}
    All SAE variants remain within 0.03 of the baseline on AI2D, MMBench, MMMU, MMStar, and TextVQA (7B results in Appendix~\ref{app:standard_benchmarks}).
  }
  \vspace{-10pt}
  \label{fig:sae_standard}
\end{wrapfigure}
Performance on standard benchmarks (AI2D, MMBench, MMMU, MMStar, TextVQA) is preserved within 0.03 of baseline for all variants and both sizes, and within 0.02 for the best variant (Figure~\ref{fig:sae_standard}), indicating that counterfactual grounding improvements do not come at the cost of general VQA capability.

\begin{figure}[t]
  \centering
  \includegraphics[width=\textwidth]{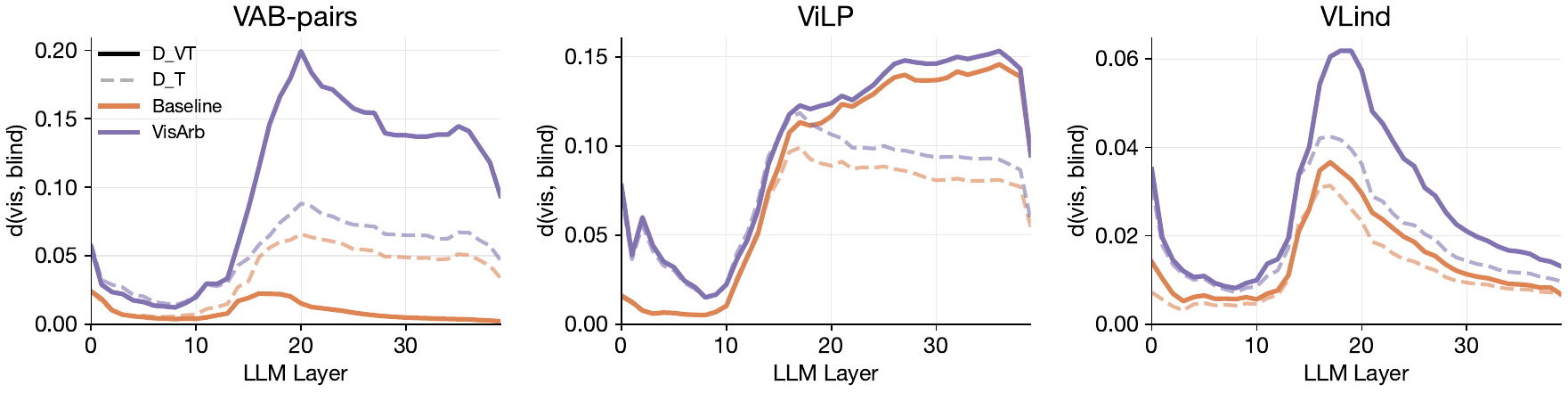}
  \vspace{-1.5em}
  \caption{
    \textbf{CoE analysis on LLaVA-1.5~13B: \visarb{} strengthens visual propagation.}
    The SAE variant (purple) shows higher $d(\mathrm{vis},\mathrm{blind})$ than the baseline (orange) on VAB-pairs and VLind, and only marginally higher on ViLP.
    On VAB-pairs, the baseline $D_\mathrm{VT}$ stays near zero, while the SAE model develops a clear gap consistent with the larger share of vision-dependent samples after the bottleneck.
  }
  \label{fig:llava_coe}
\end{figure}

\myparagraph{Mechanistic corroboration.}
To check that behavioral improvements reflect a genuine mechanistic change, we apply CoE analysis to both the LLaVA-1.5~13B baseline and the best SAE variant (encode-only CC3M).
The SAE model shows stronger visual propagation on VAB-pairs and VLind and only a marginal increase on ViLP (Figure~\ref{fig:llava_coe}).
On VAB-pairs, the baseline $D_\mathrm{VT}$ stays near $0.02$, below its $D_\mathrm{T}$ (${\approx}0.06$), whereas the SAE model develops a clear gap with $D_\mathrm{VT}$ peaking at ${\approx}0.20$.
EVA changes less than CoE: the curves overlap on ViLP and rise moderately on VAB-pairs and VLind (Appendix~\ref{app:eva_llava}).
The gains in \scb{} and \slp{} are therefore accompanied by stronger visual representations in the residual stream, consistent with the bottleneck making visual evidence more accessible to the arbitration mechanism.

\myparagraph{Why SAE features may help arbitration.}
A dense visual feature $\mathbf{v}_i \in \mathbb{R}^{d_v}$ encodes a superposition of visual concepts entangled in a single continuous vector, which must compete with text representations already structured around discrete, language-aligned concepts.
The early-layer arbitration mechanism operates on precisely such concept-level representations: steering individual SAE latents at layers~4--8 produces large behavioral changes, while steering dense residual-stream directions at the same layers has negligible effect.
A sparse SAE activation instead is an explicit additive sum of $K = 20$ concept directions $W_{\mathrm{dec},j}$ whose magnitudes directly reflect concept strength in the image.
This format is structurally closer to how the LLM represents language and may be easier to act on at the layers where the arbitration decision is made.

\section{Conclusion and Discussion}

We asked when counterfactual visual grounding failures worsen, why they arise, and how to mitigate them.
Across 22 checkpoints from six model families, we find that language-prior bias grows with scale on VAB and ViLP and does not shrink on VLind-OE.
Mechanistic analysis suggests that visual information is faithfully encoded at every layer, yet the language prior is shaped in the early layers (4--8) before visual signals integrate in the middle of the network (layers 14--19), so the arbitration is effectively decided before visual evidence becomes available.
\visarb{} addresses this at training time by replacing dense visual feature maps with sparse, concept-aligned representations that are legible to the arbitration mechanism. Applied to LLaVA-1.5~13B, this yields substantial gains in conflict recognition (\scb{} $+32$~pp) and language-prior override (\slp{} $+22$~pp) while preserving performance across standard VQA benchmarks.

\myparagraph{Limitations and future directions.}
Our study is limited by the available counterfactual visual grounding benchmarks, which are largely machine-generated and may not reflect the ambiguity of real visual data. Some edits create borderline cases, where it is unclear whether an implausible object should retain its original label. These datasets are therefore controlled stress tests rather than deployment proxies. Medical imaging would offer a more realistic setting, where anomalies are common and deviations from learned priors can be consequential, but large-scale expert-validated benchmarks of this kind are not yet available. Probing and steering use a single model (Gemma~3~4B), and \visarb{} is tested only on LLaVA-1.5 at two sizes, so the early-layer account and the gains may not transfer to other architectures.

\myparagraph{Broader impacts.}
Improving MLLM reliability in counterfactual grounding has direct benefits for safety-critical applications such as medical imaging and quality inspection, where models must respond to visual evidence rather than learned stereotypes. The SAE feature search and steering methodology introduced here could in principle also be used to amplify language-prior reliance, although we see no direct path to harmful deployment from the present work.

\section*{Acknowledgments}
The authors gratefully acknowledge the Gauss Centre for Supercomputing e.V. (www.gausscentre.eu) for funding this project by providing computing time on the Supercomputer JUPITER at J\"ulich Supercomputing Centre (JSC). This work was supported by the EuroHPC JU and the Gauss Centre for Supercomputing (GCS) through funding by the European Commission, German Federal Ministry of Research, Technology and Space (BMFTR), the Ministry of Culture and Science of the State of North Rhine-Westphalia (MKW). This work was also partially funded by the ERC (853489 - DEXIM) and the Alfried Krupp von Bohlen und Halbach Foundation, which we thank for their generous support.

\newpage

\bibliographystyle{unsrt}
\bibliography{references}

@article{liu2023visual,
  title={Visual instruction tuning},
  author={Liu, Haotian and Li, Chunyuan and Wu, Qingyang and Lee, Yong Jae},
  journal={Advances in Neural Information Processing Systems},
  volume={36},
  pages={34892--34916},
  year={2023}
}

@article{alayrac2022flamingo,
  title={{Flamingo}: A visual language model for few-shot learning},
  author={Alayrac, Jean-Baptiste and Donahue, Jeff and Luc, Pauline and Miech, Antoine and Barr, Iain and Hasson, Yana and Lenc, Karel and Mensch, Arthur and Millican, Katherine and Reynolds, Malcolm and others},
  journal={Advances in Neural Information Processing Systems},
  volume={35},
  pages={23716--23736},
  year={2022}
}

@inproceedings{li2023blip,
  title={{BLIP-2}: Bootstrapping language-image pre-training with frozen image encoders and large language models},
  author={Li, Junnan and Li, Dongxu and Savarese, Silvio and Hoi, Steven},
  booktitle={International Conference on Machine Learning},
  pages={19730--19742},
  year={2023},
  organization={PMLR}
}

@article{vo2025vision,
  title={Vision language models are biased},
  author={Vo, An and Nguyen, Khai-Nguyen and Taesiri, Mohammad Reza and Dang, Vy Tuong and Nguyen, Anh Totti and Kim, Daeyoung},
  journal={arXiv preprint arXiv:2505.23941},
  year={2025}
}

@article{luo2024probing,
  title={Probing visual language priors in {VLMs}},
  author={Luo, Tiange and Cao, Ang and Lee, Gunhee and Johnson, Justin and Lee, Honglak},
  journal={arXiv preprint arXiv:2501.00569},
  year={2024}
}

@inproceedings{lee2025vlind,
  title={{VLind-Bench}: Measuring language priors in large vision-language models},
  author={Lee, Kang-il and Kim, Minbeom and Yoon, Seunghyun and Kim, Minsung and Lee, Dongryeol and Koh, Hyukhun and Jung, Kyomin},
  booktitle={Findings of the Association for Computational Linguistics: NAACL 2025},
  pages={4129--4144},
  year={2025}
}

@article{gemma2025gemma3,
  title={Gemma 3 technical report},
  author={{Gemma Team, Google DeepMind}},
  journal={arXiv preprint arXiv:2503.19786},
  year={2025}
}

@article{zhu2025internvl3,
  title={{InternVL3}: Exploring advanced training and test-time recipes for open-source multimodal models},
  author={Zhu, Jinguo and Wang, Weiyun and Chen, Zhe and Liu, Zhaoyang and Ye, Shenglong and Gu, Lixin and Tian, Hao and Duan, Yuchen and Su, Weijie and Shao, Jie and others},
  journal={arXiv preprint arXiv:2504.10479},
  year={2025}
}

@inproceedings{liu2024improved,
  title={Improved baselines with visual instruction tuning},
  author={Liu, Haotian and Li, Chunyuan and Li, Yuheng and Lee, Yong Jae},
  booktitle={Proceedings of the IEEE/CVF Conference on Computer Vision and Pattern Recognition},
  pages={26296--26306},
  year={2024}
}

@article{li2024llava,
  title={{LLaVA-OneVision}: Easy visual task transfer},
  author={Li, Bo and Zhang, Yuanhan and Guo, Dong and Zhang, Renrui and Li, Feng and Zhang, Hao and Zhang, Kaichen and Zhang, Peiyuan and Li, Yanwei and Liu, Ziwei and others},
  journal={arXiv preprint arXiv:2408.03326},
  year={2024}
}

@article{bai2025qwen25vl,
  title={{Qwen2.5-VL} technical report},
  author={Bai, Shuai and Chen, Keqin and Liu, Xuejing and Wang, Jialin and Ge, Wenbin and Song, Sibo and Dang, Kai and Wang, Peng and Wang, Shijie and Tang, Jun and others},
  journal={arXiv preprint arXiv:2502.13923},
  year={2025}
}

@article{bai2025qwen3vl,
  title={{Qwen3-VL} technical report},
  author={Bai, Shuai and Cai, Yuxuan and Chen, Ruizhe and Chen, Keqin and Chen, Xionghui and Cheng, Zesen and Deng, Lianghao and Ding, Wei and Gao, Chang and others},
  journal={arXiv preprint arXiv:2511.21631},
  year={2025}
}

@inproceedings{lin2022truthfulqa,
  title={{TruthfulQA}: Measuring how models mimic human falsehoods},
  author={Lin, Stephanie and Hilton, Jacob and Evans, Owain},
  booktitle={Proceedings of the 60th Annual Meeting of the Association for Computational Linguistics (Volume 1: Long Papers)},
  pages={3214--3252},
  year={2022}
}

@article{mckenzie2023inverse,
  title={Inverse scaling: When bigger isn't better},
  author={McKenzie, Ian R and Lyzhov, Alexander and Pieler, Michael and Parrish, Alicia and Mueller, Aaron and Prabhu, Ameya and McLean, Euan and Kirtland, Aaron and Ross, Alexis and Liu, Alisa and others},
  journal={arXiv preprint arXiv:2306.09479},
  year={2023}
}

@inproceedings{wei2023inverse,
  title={Inverse scaling can become {U}-shaped},
  author={Wei, Jason and Kim, Najoung and Tay, Yi and Le, Quoc},
  booktitle={Proceedings of the 2023 Conference on Empirical Methods in Natural Language Processing},
  pages={15580--15591},
  year={2023}
}

@article{long2025understanding,
  title={Understanding language prior of {LVLMs} by contrasting chain-of-embedding},
  author={Long, Lin and Oh, Changdae and Park, Seongheon and Li, Sharon},
  journal={arXiv preprint arXiv:2509.23050},
  year={2025}
}

@article{ferrando2026languagemodels,
  title={Language models can explain visual features via steering},
  author={Ferrando, Javier and Lopez-Cuena, Enrique and Martin-Torres, Pablo Agustin and Hinjos, Daniel and Arias-Duart, Anna and Garcia-Gasulla, Dario},
  journal={arXiv preprint arXiv:2603.22593},
  year={2026}
}

@article{panickssery2023steering,
  title={Steering {Llama} 2 via contrastive activation addition},
  author={Panickssery, Nina and Gabrieli, Nick and Schulz, Julian and Tong, Meg and Hubinger, Evan and Turner, Alexander Matt},
  journal={arXiv preprint arXiv:2312.06681},
  year={2023}
}

@article{zou2023representation,
  title={Representation engineering: A top-down approach to {AI} transparency},
  author={Zou, Andy and Phan, Long and Chen, Sarah and Campbell, James and Guo, Phillip and Ren, Richard and Pan, Alexander and Yin, Xuwang and Mazeika, Mantas and Dombrowski, Ann-Kathrin and others},
  journal={arXiv preprint arXiv:2310.01405},
  year={2023}
}

@misc{deepmind2025gemma_scope2,
  title={Gemma Scope 2: Technical paper},
  author={{Google DeepMind}},
  year={2025},
  howpublished={\url{https://storage.googleapis.com/deepmind-media/DeepMind.com/Blog/gemma-scope-2-helping-the-ai-safety-community-deepen-understanding-of-complex-language-model-behavior/Gemma_Scope_2_Technical_Paper.pdf}},
  note={Technical report}
}

@article{cunningham2023sparse,
  title={Sparse autoencoders find highly interpretable features in language models},
  author={Cunningham, Hoagy and Ewart, Aidan and Riggs, Logan and Huben, Robert and Sharkey, Lee},
  journal={arXiv preprint arXiv:2309.08600},
  year={2023}
}

@article{pach2025sparse,
  title={Sparse autoencoders learn monosemantic features in vision-language models},
  author={Pach, Mateusz and Karthik, Shyamgopal and Bouniot, Quentin and Belongie, Serge and Akata, Zeynep},
  journal={arXiv preprint arXiv:2504.02821},
  year={2025}
}

@article{lim2024sparse,
  title={Sparse autoencoders reveal selective remapping of visual concepts during adaptation},
  author={Lim, Hyesu and Choi, Jinho and Choo, Jaegul and Schneider, Steffen},
  journal={arXiv preprint arXiv:2412.05276},
  year={2024}
}

@article{zaigrajew2025interpreting,
  title={Interpreting {CLIP} with hierarchical sparse autoencoders},
  author={Zaigrajew, Vladimir and Baniecki, Hubert and Biecek, Przemyslaw},
  journal={arXiv preprint arXiv:2502.20578},
  year={2025}
}

@article{zhou2025extracting,
  title={Extracting visual facts from intermediate layers for mitigating hallucinations in multimodal large language models},
  author={Zhou, Haoran and Zhang, Zihan and Chen, Hao},
  journal={arXiv preprint arXiv:2507.15652},
  year={2025}
}

@article{nooralahzadeh2026arbitrationfailure,
  title={Arbitration failure, not perceptual blindness: How vision-language models resolve visual-linguistic conflicts},
  author={Nooralahzadeh, Farhad and Rohanian, Omid and Zhang, Yi and F{\"u}rst, Jonathan and Stockinger, Kurt},
  journal={arXiv preprint arXiv:2604.09364},
  year={2026}
}

@inproceedings{radford2021learning,
  title={Learning transferable visual models from natural language supervision},
  author={Radford, Alec and Kim, Jong Wook and Hallacy, Chris and Ramesh, Aditya and Goh, Gabriel and Agarwal, Sandhini and Sastry, Girish and Askell, Amanda and Mishkin, Pamela and Clark, Jack and others},
  booktitle={International Conference on Machine Learning},
  pages={8748--8763},
  year={2021},
  organization={PMLR}
}

@article{joseph2025steeringclipsvisiontransformer,
  title={Steering {CLIP}'s vision transformer with sparse autoencoders},
  author={Joseph, Sonia and Suresh, Praneet and Goldfarb, Ethan and Hufe, Lorenz and Gandelsman, Yossi and Graham, Robert and Bzdok, Danilo and Samek, Wojciech and Richards, Blake Aaron},
  journal={arXiv preprint arXiv:2504.08729},
  year={2025}
}

@article{venhoff2025visualrepresentationsmaplanguage,
  title={How visual representations map to language feature space in multimodal {LLMs}},
  author={Venhoff, Constantin and Khakzar, Ashkan and Joseph, Sonia and Torr, Philip and Nanda, Neel},
  journal={arXiv preprint arXiv:2506.11976},
  year={2025}
}

@article{bricken2023monosemanticity,
  title={Towards monosemanticity: Decomposing language models with dictionary learning},
  author={Bricken, Trenton and Templeton, Adly and Batson, Joshua and Chen, Brian and Jermyn, Adam and Conerly, Tom and Turner, Nick and Anil, Cem and Denison, Carson and Askell, Amanda and Lasenby, Robert and Wu, Yifan and Kravec, Shauna and Schiefer, Nicholas and Maxwell, Tim and Joseph, Nicholas and Hatfield-Dodds, Zac and Tamkin, Alex and Nguyen, Karina and McLean, Brayden and Burke, Josiah E and Hume, Tristan and Carter, Shan and Henighan, Tom and Olah, Christopher},
  journal={Transformer Circuits Thread},
  year={2023},
  note={\url{https://transformer-circuits.pub/2023/monosemantic-features/index.html}}
}

@inproceedings{deng2009imagenet,
  title={{ImageNet}: A large-scale hierarchical image database},
  author={Deng, Jia and Dong, Wei and Socher, Richard and Li, Li-Jia and Li, Kai and Fei-Fei, Li},
  booktitle={IEEE Conference on Computer Vision and Pattern Recognition},
  pages={248--255},
  year={2009},
  organization={IEEE}
}

@inproceedings{sharma2018conceptual,
  title={Conceptual Captions: A cleaned, hypernymed, image alt-text dataset for automatic image captioning},
  author={Sharma, Piyush and Ding, Nan and Goodman, Sebastian and Soricut, Radu},
  booktitle={Proceedings of the 56th Annual Meeting of the Association for Computational Linguistics (Volume 1: Long Papers)},
  pages={2556--2565},
  year={2018}
}

@article{schuhmann2021laion,
  title={{LAION-400M}: Open dataset of {CLIP}-filtered 400 million image-text pairs},
  author={Schuhmann, Christoph and Vencu, Richard and Beaumont, Romain and Kaczmarczyk, Robert and Mullis, Clayton and Katta, Aarush and Coombes, Theo and Jitsev, Jenia and Komatsuzaki, Aran},
  journal={arXiv preprint arXiv:2111.02114},
  year={2021}
}

@misc{nostalgebraist2020logitlens,
  author={nostalgebraist},
  title={Interpreting {GPT}: The logit lens},
  year={2020},
  howpublished={\url{https://www.lesswrong.com/posts/AcKRB8wDpdaN6v6ru/interpreting-gpt-the-logit-lens}},
  note={LessWrong blog post}
}

@article{lmms_eval,
  title={{LMMs-Eval}: Reality check on the evaluation of large multimodal models},
  author={Zhang, Kaichen and Li, Bo and Zhang, Peiyuan and Pu, Fanyi and Cahyono, Joshua Adrian and Hu, Kairui and Liu, Shuai and Zhang, Yuanhan and Yang, Jingkang and Li, Chunyuan and Liu, Ziwei},
  journal={arXiv preprint arXiv:2407.12772},
  year={2024}
}

\newpage

\appendix

\section{Probe Methodology Details}
\label{app:probes}

\myparagraph{Probe design.}
For each benchmark, we define the probe target as follows.
\textbf{VAB}: binary or 3-class prediction of the ground-truth visual attribute (leg count for animals, logo count, and star count bucket for flags).
Training data: all samples (original and counterfactual images) labeled with the original ground truth.
\textbf{VLind}: binary prediction of image condition (factual~$= 1$, counterfactual~$= 0$).
\textbf{ViLP}: binary prediction of the correct candidate answer (at chance due to feature design, see below).

Probes are logistic regression classifiers trained on the last-token hidden state (dimension 2560 for Gemma~3~4B).
We use 5-fold cross-validation with pair-level group assignment to prevent leakage between original/counterfactual image pairs.

\myparagraph{Limitations of the VLind probe.}
The factual-vs-counterfactual task conflates image-level difference with concept-level encoding.
The two images are visually distinct (different photograph of the same entity in different conditions), so CLIP alone would likely achieve high AUC.
The result confirms the model distinguishes the images but does not directly confirm it encodes the semantic concept that the two images differ on.

\myparagraph{ViLP probe limitation.}
The feature vector used for ViLP was $[\mathbf{h}_{\text{layer}}; \mathbf{e}(\text{first token of answer})]$, where $\mathbf{h}_{\text{layer}}$ is the hidden state (identical for all three candidates within a question).
This gives the probe no interaction term between the hidden state and the answer candidate, so it cannot distinguish candidates.
A bilinear probe or direct use of model logits would be appropriate for ViLP.

\section{SAE Feature Search Details}
\label{app:feature_search}

\subsection{Full Methodology}

We use Gemma Scope~2 16K IT SAEs~\cite{deepmind2025gemma_scope2} at medium L0 level, loaded for the residual stream (\texttt{resid\_post}) of each target layer.
The SAE has $d_{\mathrm{SAE}} = 16{,}384$ latents and a BatchTopK sparsity constraint. A latent is considered \emph{active} for a given input if its post-TopK activation value is strictly positive.

For each dataset, we run two forward passes per sample through Gemma~3~4B: a \emph{vis} pass with the real image and a \emph{blind} pass with zeroed pixel values.
Hidden states are extracted at the last input token position (the position immediately before generation begins), which integrates context from all preceding tokens and is the standard probe location for next-token prediction behavior.
Sample sizes are: VAB (928), VAB-pairs (528, i.e.\ 264 factual/counterfactual image pairs pooled), ViLP (600, i.e.\ 300 questions $\times$ 2 visual-grounding images), and VLind (302).

For each SAE latent $j$ and each dataset, we compute activation frequencies under each condition:
\begin{align}
  f_{\mathrm{vis},j} &= \frac{1}{N}\sum_{i=1}^{N} \mathbf{1}[\text{latent } j \text{ active on sample } i \text{ under vis}], \\
  f_{\mathrm{blind},j} &= \frac{1}{N}\sum_{i=1}^{N} \mathbf{1}[\text{latent } j \text{ active on sample } i \text{ under blind}],
\end{align}
and define the separation score $s_{\mathrm{visual},j} = f_{\mathrm{vis},j} - f_{\mathrm{blind},j}$.

\myparagraph{Asymmetric noise filter.}
Following Ferrando et al.~\cite{ferrando2026languagemodels}, we exclude latents that fire on more than 2\% of blank-image (blind) samples from the visual-reliance ranking, as such latents respond to text context rather than the image.
After filtering, 16{,}263--16{,}352 latents (out of 16{,}384) remain eligible per dataset/layer combination.
The filter is \emph{not} applied to the language-prior ranking, because the blind condition is itself the positive signal for prior latents. Filtering on it would suppress the targets.

The search is run at 13 layers spanning the full network: 4, 8, 13, 16, 17, 20, 21, 22, 24, 25, 28, 30, and~31.
For the steering experiments (Section~\ref{sec:mechanistic_results}), we select the top-ranked visual-reliance latent per layer as the steering direction.

\subsection{Per-Layer Top Latents and Scores}

\begin{figure}[h]
  \centering
  \includegraphics[width=0.8\textwidth]{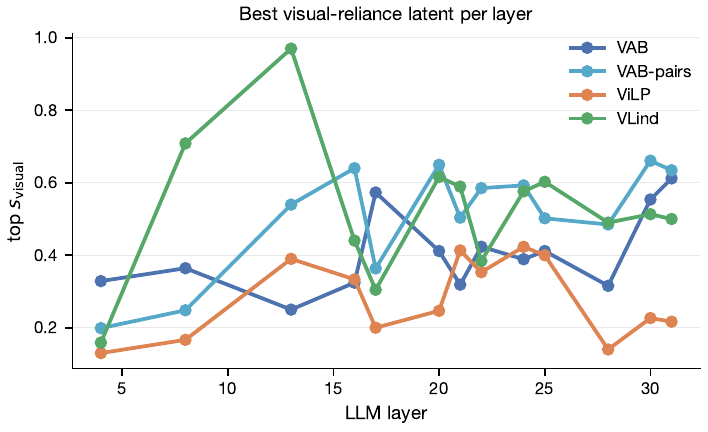}
  \caption{
    \textbf{Best visual-reliance separation score per layer.}
    Each curve shows the maximum $s_{\mathrm{visual}}$ across all latents (after noise filtering) at each probed layer, for each dataset.
    VLind peaks sharply at layer~13 ($s = 0.97$, latent~12115 activates on 97\% of vis samples and 0\% of blind samples) before dropping, suggesting a dataset-specific visual-semantic integration event at that layer.
    VAB and VAB-pairs rise more gradually toward later layers.
    ViLP scores are consistently lower, reflecting the coarser image-text alignment in that benchmark's triplet format.
  }
  \label{fig:top_visual_per_layer}
\end{figure}

Table~\ref{tab:top_visual_latents} reports the top visual-reliance latent index and separation score for each layer and dataset.
Figure~\ref{fig:top_visual_per_layer} plots the best $s_{\mathrm{visual}}$ across layers.

\begin{table}[t]
  \centering
  \caption{
    \textbf{Top-3 visual-reliance latents per layer per dataset.}
    For each layer and dataset we report the GemmaScope~16K latent indices and
    separation scores ($s_{\mathrm{visual}} = f_{\mathrm{vis}} - f_{\mathrm{blind}}$)
    for the three highest-ranked latents after the asymmetric noise filter.
    Dashes (--) indicate that no additional latent exceeds a separation score of zero.
    Bolded indices recur across datasets: latent~346 (layer~4, VAB/VAB-pairs),
    latent~454 (layer~20, VAB/VAB-pairs), latent~13898 (layer~24, VAB/VAB-pairs),
    latents~1733 and~14598 (layers~30-31, VAB/VAB-pairs).
    Score decay from rank~1 to rank~3 is notably steep for ViLP and VLind at layer~4,
    where only one latent clears the noise filter, and for VLind at layer~8, where the
    top latent ($s{=}0.709$) is five times stronger than the next ($s{=}0.149$).
  }
  \label{tab:top_visual_latents}
  \small
  \setlength{\tabcolsep}{3.pt}
  \begin{subtable}[t]{0.48\textwidth}
    \centering
    \caption*{VAB}
    \begin{tabular}{r rr rr rr}
      \toprule
      & \multicolumn{2}{c}{\#1} & \multicolumn{2}{c}{\#2} & \multicolumn{2}{c}{\#3} \\
      \cmidrule(lr){2-3}\cmidrule(lr){4-5}\cmidrule(lr){6-7}
      Layer & idx & $s$ & idx & $s$ & idx & $s$ \\
      \midrule
      4  & \textbf{346}   & 0.329 & 11890 & 0.111 & 237   & 0.072 \\
      8  & 13659 & 0.364 & 15944 & 0.102 & 9721  & 0.095 \\
      13 & 1691  & 0.250 & 14241 & 0.232 & 3811  & 0.212 \\
      16 & 12002 & 0.324 & 9504  & 0.295 & 4931  & 0.258 \\
      17 & 11149 & 0.573 & 4082  & 0.361 & 12175 & 0.296 \\
      20 & \textbf{454}   & 0.412 & 4395  & 0.318 & 4835  & 0.262 \\
      21 & 13072 & 0.319 & 4395  & 0.290 & 11315 & 0.255 \\
      22 & 5788  & 0.423 & 9574  & 0.347 & 1950  & 0.319 \\
      24 & \textbf{13898} & 0.389 & 12650 & 0.352 & 15892 & 0.330 \\
      25 & 9597  & 0.412 & 6978  & 0.319 & 4888  & 0.294 \\
      28 & 5290  & 0.316 & 5098  & 0.292 & 14814 & 0.278 \\
      30 & \textbf{1733}  & 0.554 & 11454 & 0.408 & 9101  & 0.402 \\
      31 & \textbf{14598} & 0.612 & 654   & 0.471 & 9083  & 0.351 \\
      \bottomrule
    \end{tabular}
  \end{subtable}
  \hfill
  \begin{subtable}[t]{0.48\textwidth}
    \centering
    \caption*{VAB-pairs}
    \begin{tabular}{r rr rr rr}
      \toprule
      & \multicolumn{2}{c}{\#1} & \multicolumn{2}{c}{\#2} & \multicolumn{2}{c}{\#3} \\
      \cmidrule(lr){2-3}\cmidrule(lr){4-5}\cmidrule(lr){6-7}
      Layer & idx & $s$ & idx & $s$ & idx & $s$ \\
      \midrule
      4  & \textbf{346}   & 0.199 & 11890 & 0.093 & 10546 & 0.027 \\
      8  & 13983 & 0.248 & 12207 & 0.186 & 11914 & 0.074 \\
      13 & 15862 & 0.540 & 1691  & 0.383 & 14878 & 0.259 \\
      16 & 1702  & 0.640 & 9840  & 0.534 & 9504  & 0.379 \\
      17 & 13942 & 0.364 & 4082  & 0.309 & 13449 & 0.299 \\
      20 & \textbf{454}   & 0.650 & 13497 & 0.438 & 4835  & 0.388 \\
      21 & 2059  & 0.504 & 13072 & 0.456 & 12223 & 0.453 \\
      22 & 12943 & 0.585 & 13715 & 0.532 & 5788  & 0.519 \\
      24 & \textbf{13898} & 0.593 & 11929 & 0.559 & 12322 & 0.496 \\
      25 & 6978  & 0.502 & 10491 & 0.434 & 4888  & 0.434 \\
      28 & 5098  & 0.485 & 15538 & 0.441 & 9729  & 0.426 \\
      30 & \textbf{1733}  & 0.661 & 11454 & 0.633 & 8696  & 0.580 \\
      31 & \textbf{14598} & 0.634 & 9083  & 0.555 & 654   & 0.547 \\
      \bottomrule
    \end{tabular}
  \end{subtable}

  \vspace{0.8em}

  \begin{subtable}[t]{0.48\textwidth}
    \centering
    \caption*{ViLP}
    \begin{tabular}{r rr rr rr}
      \toprule
      & \multicolumn{2}{c}{\#1} & \multicolumn{2}{c}{\#2} & \multicolumn{2}{c}{\#3} \\
      \cmidrule(lr){2-3}\cmidrule(lr){4-5}\cmidrule(lr){6-7}
      Layer & idx & $s$ & idx & $s$ & idx & $s$ \\
      \midrule
      4  & 11890 & 0.130 & \multicolumn{2}{c}{--} & \multicolumn{2}{c}{--} \\
      8  & 14552 & 0.167 & 10731 & 0.117 & 3105  & 0.117 \\
      13 & 10796 & 0.390 & 12825 & 0.387 & 15538 & 0.350 \\
      16 & 9504  & 0.333 & 1201  & 0.277 & 16110 & 0.180 \\
      17 & 1204  & 0.200 & 6921  & 0.193 & 4766  & 0.177 \\
      20 & 13051 & 0.247 & 12707 & 0.197 & 11586 & 0.190 \\
      21 & 15507 & 0.413 & 16070 & 0.327 & 4210  & 0.307 \\
      22 & 2848  & 0.353 & 15310 & 0.240 & 6105  & 0.233 \\
      24 & 6837  & 0.423 & 6658  & 0.410 & 6597  & 0.303 \\
      25 & 5213  & 0.400 & 6246  & 0.310 & 13643 & 0.283 \\
      28 & 14283 & 0.140 & 4172  & 0.127 & 10059 & 0.120 \\
      30 & 7567  & 0.227 & 12268 & 0.120 & 15810 & 0.057 \\
      31 & 2771  & 0.217 & 13506 & 0.117 & 13501 & 0.107 \\
      \bottomrule
    \end{tabular}
  \end{subtable}
  \hfill
  \begin{subtable}[t]{0.48\textwidth}
    \centering
    \caption*{VLind}
    \begin{tabular}{r rr rr rr}
      \toprule
      & \multicolumn{2}{c}{\#1} & \multicolumn{2}{c}{\#2} & \multicolumn{2}{c}{\#3} \\
      \cmidrule(lr){2-3}\cmidrule(lr){4-5}\cmidrule(lr){6-7}
      Layer & idx & $s$ & idx & $s$ & idx & $s$ \\
      \midrule
      4  & 9814  & 0.159 & \multicolumn{2}{c}{--} & \multicolumn{2}{c}{--} \\
      8  & 8769  & 0.709 & 14009 & 0.149 & 7956  & 0.046 \\
      13 & 12115 & 0.970 & 13940 & 0.930 & 6438  & 0.742 \\
      16 & 9200  & 0.440 & 8021  & 0.371 & 14228 & 0.318 \\
      17 & 2597  & 0.305 & 8388  & 0.288 & 9031  & 0.238 \\
      20 & 15824 & 0.616 & 653   & 0.460 & 16280 & 0.361 \\
      21 & 12388 & 0.589 & 14443 & 0.563 & 4125  & 0.490 \\
      22 & 3455  & 0.384 & 4277  & 0.338 & 2341  & 0.308 \\
      24 & 15334 & 0.576 & 6394  & 0.497 & 15073 & 0.470 \\
      25 & 14920 & 0.603 & 5675  & 0.526 & 4864  & 0.507 \\
      28 & 13106 & 0.490 & 9875  & 0.417 & 14136 & 0.354 \\
      30 & 6655  & 0.513 & 11030 & 0.503 & 6004  & 0.490 \\
      31 & 13170 & 0.500 & 14933 & 0.411 & 5678  & 0.374 \\
      \bottomrule
    \end{tabular}
  \end{subtable}
\end{table}

\subsection{Cross-Dataset Latent Overlap}
\label{app:overlap}

To test whether visual-reliance representations are shared or task-specific, we compute the pairwise overlap of the top-50 visual latents (by $s_{\mathrm{visual}}$) across datasets at each layer and average over layers.
Results: VAB vs.\ VAB-pairs, 66\% (expected, as both use VAB images). All other pairs are below 14\%: VAB vs.\ ViLP, 11\%, VAB vs.\ VLind, 13\%, VAB-pairs vs.\ ViLP, 11\%, VAB-pairs vs.\ VLind, 5\%, and ViLP vs.\ VLind, 3\%.
The near-zero overlap between ViLP and VLind, and the low overlap between VAB and either, support the claim in Section~\ref{sec:mechanistic_results} that there is no single universal ``look-at-image'' direction in Gemma Scope 16K, and that the latents mediating visual reliance are largely task-specific.

\section{EVA Analysis}
\label{app:eva}

\subsection{Method}

We adapt the EVA framework of Zhou et al.~\cite{zhou2025extracting}, which applies the logit-lens technique~\cite{nostalgebraist2020logitlens} to localize where visual information begins to shape the model's output distribution.
At each layer $\ell$, the last-token hidden state is projected through the language model head to produce an intermediate next-token distribution $p^\ell \in \Delta^{|V|}$.
The Jensen--Shannon (JS) divergence between distributions for two input conditions then indicates the layer at which the two inputs begin to produce measurably different predictions.

We employ two complementary variants:

\myparagraph{Standard EVA ($\mathrm{vis} \,\|\, \mathrm{blind}$).}
\begin{equation}
  \mathrm{JSD}^\ell_{\mathrm{std}} = \mathrm{JS}\!\left(p^\ell_{\mathrm{vis}} \,\|\, p^\ell_{\mathrm{blind}}\right),
\end{equation}
where $p^\ell_{\mathrm{vis}}$ uses the real image and $p^\ell_{\mathrm{blind}}$ uses zeroed pixels.
This measures where the model starts noticing that an image is present at all, as opposed to a blank input.

\myparagraph{CF-discriminative EVA ($\mathrm{vis} \,\|\, \mathrm{cf}$).}
\begin{equation}
  \mathrm{JSD}^\ell_{\mathrm{cf}} = \mathrm{JS}\!\left(p^\ell_{\mathrm{vis}} \,\|\, p^\ell_{\mathrm{cf}}\right),
\end{equation}
where $p^\ell_{\mathrm{cf}}$ uses the matched counterfactual image (e.g.\ factual vs.\ counterfactual object for VAB-pairs, or prior-matching vs.\ visual-grounding image for ViLP/VLind).
This is a strictly harder probe than the standard variant: both inputs contain a real image, so divergence isolates the layer at which the model begins to distinguish \emph{between} the two semantically different images, rather than merely detecting the presence of any visual content.
Near-zero $\mathrm{JSD}^\ell_{\mathrm{cf}}$ at all layers would indicate the model's intermediate predictions are fully image-agnostic on the relevant dimension.

\subsection{EVA Results with Gemma~3~4B}

\begin{figure}[h]
  \centering
  \includegraphics[width=\textwidth]{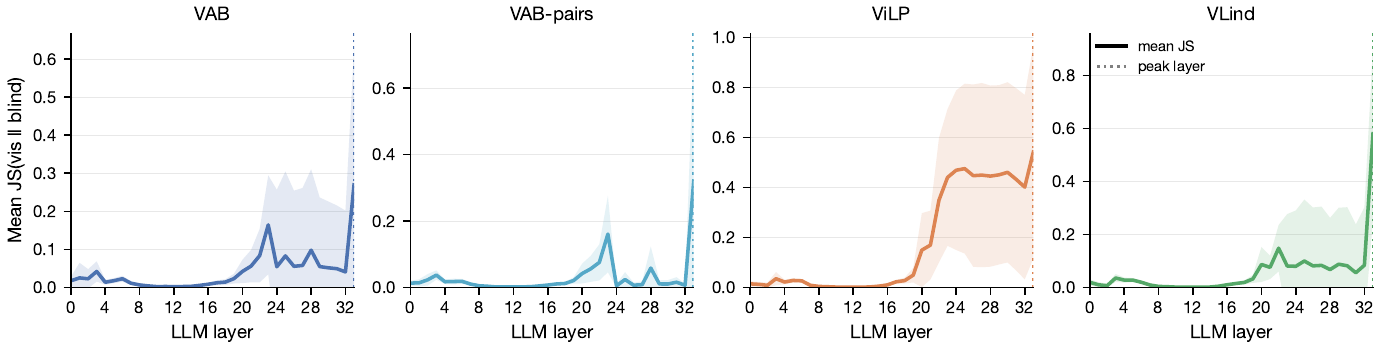}
  \caption{
    \textbf{Standard EVA ($\mathrm{vis} \,\|\, \mathrm{blind}$) on Gemma~3~4B.}
    Mean layer-wise JS divergence between visual and blind (zeroed-pixel) forward passes across four datasets.
    VAB and VAB-pairs remain low until the last layers (peak $\approx 0.3$ at layer~33), while ViLP rises steeply from layer~22 (peak $\approx 0.5$). VLind rises moderately from layer~20 to $\approx 0.1$ and jumps to $\approx 0.6$ at layer~33.
    The late rise for all datasets indicates that the model's intermediate output distribution remains insensitive to visual input through most of the network.
  }
  \label{fig:eva_std}
\end{figure}

\begin{figure}[h]
  \centering
  \includegraphics[width=\textwidth]{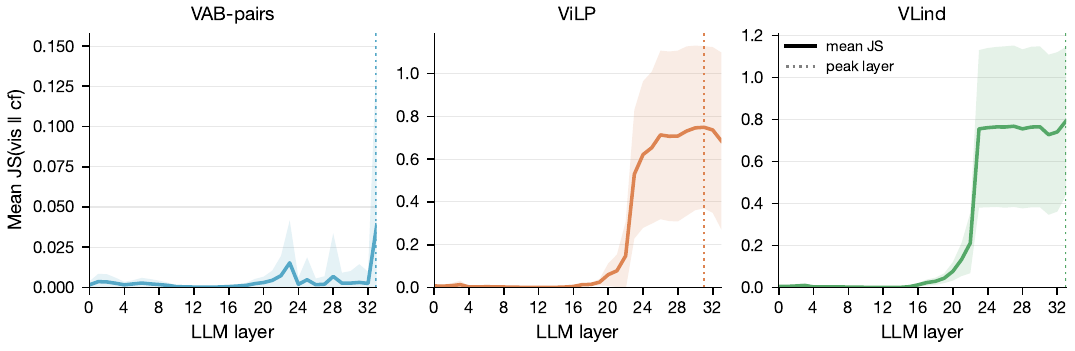}
  \caption{
    \textbf{CF-discriminative EVA ($\mathrm{vis} \,\|\, \mathrm{cf}$) on Gemma~3~4B.}
    Mean layer-wise JS divergence between original and counterfactual image forward passes.
    VAB-pairs remains near zero throughout (peak $\approx 0.04$ at layer~33), indicating the model's intermediate predictions are essentially identical for the factual and counterfactual counting images at all layers.
    ViLP and VLind rise sharply at layer~22 (to $\approx 0.7$ and $\approx 0.75$), with peaks at layers~31 and~33 respectively.
  }
  \label{fig:eva_cf}
\end{figure}

Figures~\ref{fig:eva_std} and~\ref{fig:eva_cf} reveal a key dissociation.
The standard variant (vis vs.\ blind) shows that Gemma~3~4B does eventually react to the presence of an image in ViLP and VLind, starting around layer~22.
The CF-discriminative variant (vis vs.\ cf) shows that VAB-pairs, where the counterfactual manipulation is a subtle change in object attributes, has near-zero divergence at every layer.
The model's intermediate output distribution treats the factual and counterfactual counting images as identical throughout all 34 layers, despite the model encoding the images differently (probe AUC~$\approx 1.0$; Section~\ref{sec:mechanistic_results}).

For ViLP and VLind, the CF-discriminative divergence rises sharply at layer~22, suggesting that the signal in these tasks is dominated by the presence of different visual scenes rather than a subtle feature-level distinction.
Together with the CoE analysis (Section~\ref{sec:mechanistic_results}), this defines the \emph{arbitration window}: visual information enters the residual stream at VIPs in layers~14--19 (CoE) but does not shape the output distribution until layer~22 (EVA), a gap of 3 to 8 layers in which the language prior overrides the signal.

\subsection{EVA Results with LLaVA-1.5~13B: Baseline vs.\ SAE Bottleneck}
\label{app:eva_llava}

\begin{figure}[h]
  \centering
  \includegraphics[width=\textwidth]{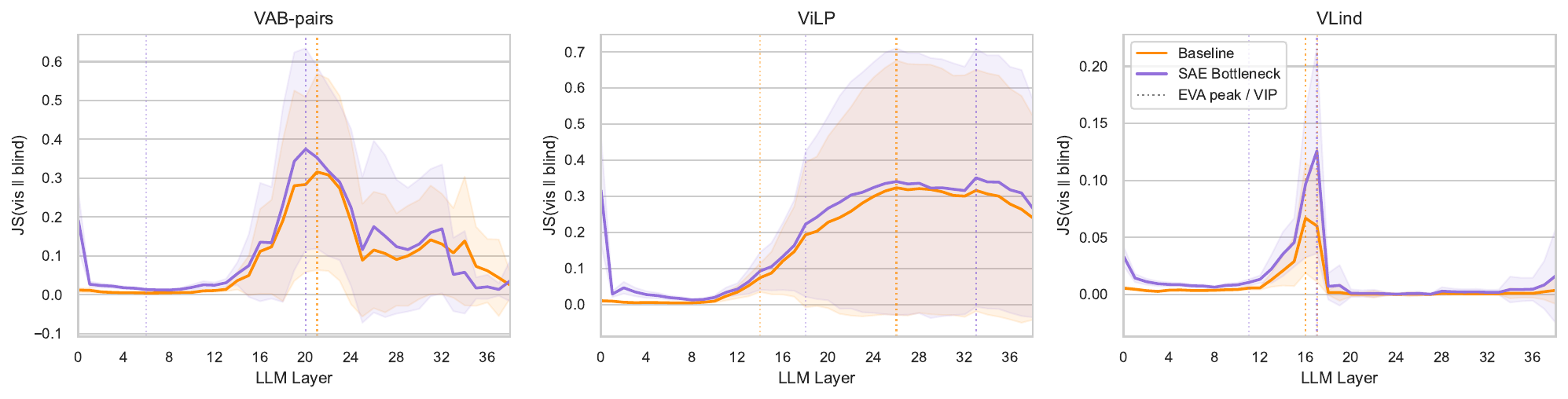}
  \caption{
    \textbf{Standard EVA ($\mathrm{vis} \,\|\, \mathrm{blind}$) for LLaVA-1.5~13B baseline vs.\ SAE encode-only CC3M.}
    Orange: baseline. Purple: SAE model. Dotted lines mark the EVA peak / VIP.
    On VAB-pairs, the SAE model reaches a slightly higher peak (${\approx}0.37$ vs.\ ${\approx}0.31$) one layer earlier.
    On ViLP, both curves overlap closely at a plateau of ${\approx}0.30$--$0.35$.
    On VLind, the SAE model shows a sharper, more localized spike at layers~16--17 (${\approx}0.13$ vs.\ ${\approx}0.07$), after which both return toward zero.
    The elevated VAB-pairs and VLind peaks are consistent with the CoE finding that the SAE model propagates visual information more strongly, and the effect on ViLP is negligible.
  }
  \label{fig:llava_eva_std}
\end{figure}

\begin{figure}[h]
  \centering
  \includegraphics[width=\textwidth]{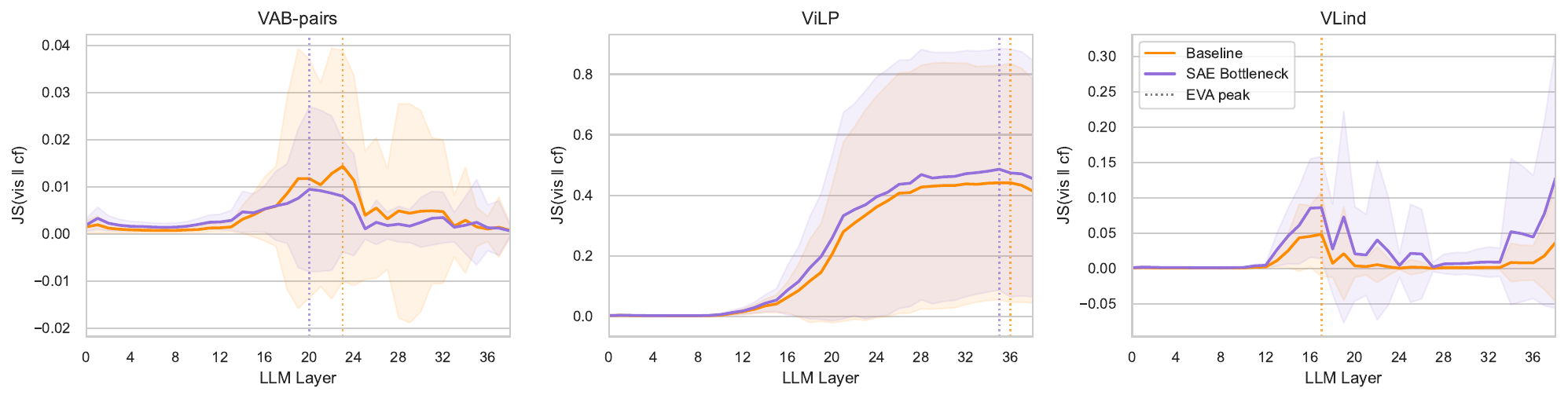}
  \caption{
    \textbf{CF-discriminative EVA ($\mathrm{vis} \,\|\, \mathrm{cf}$) for LLaVA-1.5~13B baseline vs.\ SAE encode-only CC3M.}
    Orange: baseline. Purple: SAE model.
    On VAB-pairs, both models produce near-zero divergence (below $0.015$) with high variance, and the SAE model provides no meaningful CF-discriminative signal: the model's output distribution does not change between factual and counterfactual images for this dataset even after the bottleneck intervention.
    On ViLP, both curves are similar (${\sim}0.4$--$0.5$ plateau from layer~20 onward).
    On VLind, the SAE model shows higher divergence in layers~14--20 than the baseline (peak ${\approx}0.085$ vs.\ ${\approx}0.045$) and noisier values in the last layers, consistent with its improved \scb{} score. The baseline stays near zero after layer~20.
  }
  \label{fig:llava_eva_cf}
\end{figure}

Comparing Figures~\ref{fig:llava_eva_std} and~\ref{fig:llava_eva_cf} for LLaVA corroborates the interpretation in Section~\ref{sec:sae_results}.
The standard vis-vs-blind variant shows that the SAE model elevates JS divergence for VAB-pairs (consistent with CoE showing stronger visual propagation), but the CF-discriminative variant remains near zero for VAB-pairs for both models. Even though the SAE model represents visual information more strongly, the bottleneck is not sufficient to make the model's intermediate predictions sensitive to the specific counterfactual attribute manipulation in the counting task.
On VLind, where the SAE model achieves a meaningful \slp{} improvement ($0.24 \to 0.46$), the CF-discriminative curve is modestly elevated in the early-to-mid layers (14--20), suggesting the bottleneck helps the model begin distinguishing factual from counterfactual images somewhat earlier, consistent with the \scb{} improvement (Section~\ref{sec:sae_results}).
On ViLP, both variants change little, consistent with the absence of behavioral improvement on that benchmark.

\subsection{Counterfactual (CF) Chain-of-Embedding Analysis}

The standard CoE analysis (Section~\ref{sec:mechanistic_results}) computes $d^\ell_{\mathrm{std}} = d(\mathrm{vis}, \mathrm{blind})$, measuring how strongly visual information diverges from a blank-pixel baseline.
A complementary counterfactual variant replaces the blank input with the matched counterfactual image:
\begin{equation}
  d^\ell_{\mathrm{cf}} = 1 - \cos\!\left(\mathbf{h}^\ell_{\mathrm{vis}},\, \mathbf{h}^\ell_{\mathrm{cf}}\right),
\end{equation}
where $\mathbf{h}^\ell_{\mathrm{vis}}$ and $\mathbf{h}^\ell_{\mathrm{cf}}$ are the last-token hidden states for the factual and counterfactual image, respectively.
This measures at which layer the residual stream begins to differentiate between two semantically different real images, rather than merely detecting image presence.
Because both inputs contain a real image, $d^\ell_{\mathrm{cf}}$ is a strictly harder probe than $d^\ell_{\mathrm{std}}$ and its values are typically smaller.

\begin{figure}[h]
  \centering
  \includegraphics[width=\textwidth]{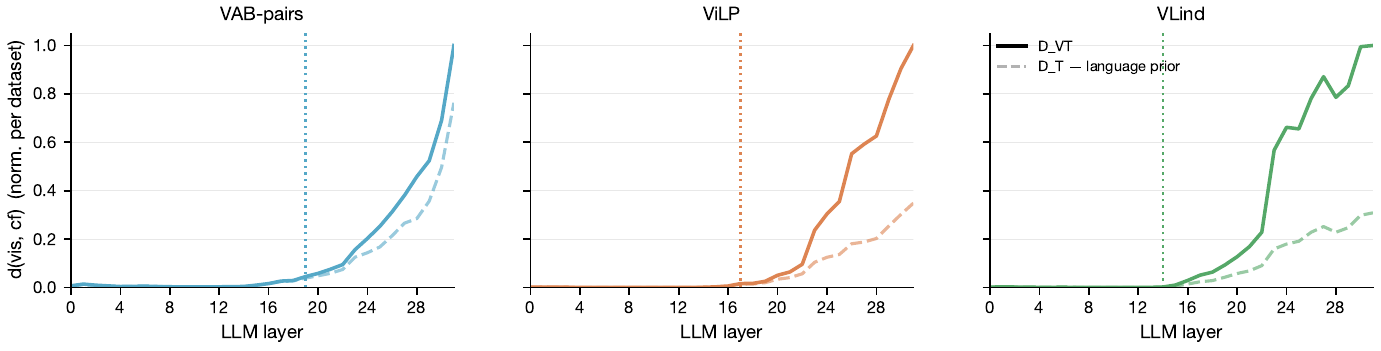}
  \caption{
    \textbf{CF CoE: $d(\mathrm{vis},\mathrm{cf})$ in Gemma~3~4B.}
    Layer-wise cosine distance between factual and counterfactual image hidden states (normalized per dataset), split by vision-dependent ($D_\mathrm{VT}$, solid) and language-prior ($D_\mathrm{T}$, dashed) samples.
    All curves stay flat until the VIP and rise afterwards.
    The $D_\mathrm{VT}$ advantage over $D_\mathrm{T}$ is present for ViLP and VLind and small for VAB-pairs, consistent with the behavioral split.
  }
  \label{fig:coe_cf}
\end{figure}

The near-zero $d^\ell_{\mathrm{cf}}$ for VAB-pairs at all layers (in raw values) directly corroborates the CF-discriminative EVA result (Figure~\ref{fig:eva_cf}): the failure to distinguish factual from counterfactual counting images is not an artifact of the logit-lens projection used in EVA, but is visible in the raw residual-stream geometry as well.
For ViLP and VLind, the residual stream does develop some sensitivity to the counterfactual distinction after the VIP, but this does not translate into behavioral change for the language-prior samples, reinforcing that the arbitration failure occurs downstream of visual encoding.

\section{Full Scaling Results}
\label{app:scaling_results}

Table~\ref{tab:full_scaling} reports all evaluated checkpoints and all metrics.
ViLP scores use the \emph{without-fact} variant throughout (see Section~\ref{sec:scaling}).
VLind-Bench reports the full four-stage cascade: $S_\mathrm{CK}$, $S_\mathrm{VP}$, $S_\mathrm{CB}$, and \slp{}.

\begin{table*}[ht]
  \centering
  \caption{
    \textbf{Full scaling results.}
    All evaluated checkpoints across six model families.
    ViLP scores use the without-fact variant.
    All values multiplied by 100.
    VAB accuracy and ViLP score: higher is better ($\uparrow$).
    VAB bias ratio and ViLP bias ratio: lower is better ($\downarrow$).
    VLind-Bench: $S_*$ are cascade-filtered pass rates; acc\textsubscript{CB} and acc\textsubscript{LP} are
    direct stage accuracies (all instances, no cascade conditioning).
    $\dagger$~LLaVA-1.5-7B answers at chance on all VLind stages, so cascade scores are shown as 0. Dashes (--) mark checkpoints not evaluated on VLind-OE.
  }
  \label{tab:full_scaling}
  
  \footnotesize
  \setlength{\tabcolsep}{2.2pt}
  \begin{tabular}{lr  rr  rr  rrrr rr  rrr}
    \toprule
    & & \multicolumn{2}{c}{VAB} & \multicolumn{2}{c}{ViLP (w/o fact)} & \multicolumn{6}{c}{VLind-Bench} & \multicolumn{3}{c}{VLind-OE} \\
    \cmidrule(lr){3-4}\cmidrule(lr){5-6}\cmidrule(lr){7-12}\cmidrule(lr){13-15}
    & & & & & & \multicolumn{4}{c}{cascade ($S_*$)} & \multicolumn{2}{c}{direct acc} & & & \\
    \cmidrule(lr){7-10}\cmidrule(lr){11-12}
    Family & Scale
      & acc\,$\uparrow$ & bias\,$\downarrow$
      & score\,$\uparrow$ & prior\,$\downarrow$
      & $S_\mathrm{CK}$\,$\uparrow$ & $S_\mathrm{VP}$\,$\uparrow$
      & $S_\mathrm{CB}$\,$\uparrow$ & \slp{}\,$\uparrow$
      & acc\textsubscript{CB}\,$\uparrow$ & acc\textsubscript{LP}\,$\uparrow$
      & acc\,$\uparrow$ & bias\,$\downarrow$ & other\,$\downarrow$ \\
    \midrule
    \multirow{3}{*}{Gemma~3}
      & 4B  & 18.0 & 47.7 & 57.7 & 83.0 & 71.0 & 89.6 & 73.9 & 60.9 & 86.2 & 74.1 & 64.8 & 14.4 & 20.8 \\
      & 12B & 19.0 & 63.8 & 52.0 & 83.7 & 90.3 & 91.2 & 80.0 & 82.7 & 88.2 & 87.3 & 70.0 & 13.9 & 16.1 \\
      & 27B & 11.5 & 56.3 & 49.0 & 85.3 & 92.4 & 90.5 & 86.9 & 82.5 & 92.9 & 90.2 & 69.5 & 13.8 & 16.7 \\
    \midrule
    \multirow{6}{*}{InternVL3}
      & 1B  & 18.0 & 47.9 & 45.2 & 62.3 & 53.4 & 87.2 & 72.0 & 68.0 & 80.4 & 71.7 & 60.1 & 13.1 & 26.9 \\
      & 2B  & 23.9 & 53.0 & 51.2 & 71.3 & 75.8 & 89.3 & 66.5 & 63.5 & 80.2 & 69.4 & 65.1 & 13.4 & 21.6 \\
      & 8B  & 20.0 & 54.5 & 45.2 & 76.3 & 91.2 & 90.5 & 58.9 & 74.9 & 72.6 & 72.1 & 66.6 & 15.7 & 17.7 \\
      & 14B & 18.1 & 69.2 & 43.7 & 81.3 & 93.6 & 90.7 & 72.8 & 75.2 & 81.1 & 74.4 & 68.6 & 14.5 & 16.9 \\
      & 38B & 15.9 & 55.6 & 49.5 & 84.3 & 95.5 & 92.9 & 80.9 & 75.7 & 89.2 & 82.7 & 71.7 & 12.7 & 15.6 \\
      & 78B & 20.0 & 67.8 & 56.7 & 87.0 & 96.9 & 93.6 & 82.8 & 78.9 & 91.0 & 87.2 & 72.3 & 12.9 & 14.7 \\
    \midrule
    \multirow{2}{*}{LLaVA-1.5}
      & 7B  & 16.3 & 42.7 & 37.5 & 68.7 &  0.0 &  0.0 &  0.0 &  0.0$^\dagger$ & 50.0 & 50.0 & 64.8 & 19.5 & 15.8 \\
      & 13B & 15.7 & 47.3 & 41.7 & 74.7 & 69.4 & 86.0 & 35.6 & 24.0 & 65.2 & 51.5 & 67.1 & 19.5 & 13.4 \\
    \midrule
    \multirow{3}{*}{LLaVA-OV}
      & 0.5B &  5.1 & 13.4 & 50.2 & 61.3 & 39.4 & 92.4 & 54.2 & 59.8 & 70.8 & 66.9 & 58.2 & 17.7 & 24.1 \\
      & 7B   & 19.6 & 53.8 & 48.8 & 75.7 & 90.3 & 93.6 & 66.8 & 67.7 & 80.2 & 71.2 & 68.8 & 17.5 & 13.7 \\
      & 72B  & 19.5 & 59.8 & 48.3 & 77.0 & 96.7 & 93.4 & 78.4 & 85.2 & 89.3 & 92.2 & 74.4 & 13.9 & 11.7 \\
    \midrule
    \multirow{4}{*}{Qwen2.5-VL}
      & 3B  & 19.7 & 52.1 & 49.7 & 73.7 & 82.7 & 90.0 & 75.9 & 66.1 & 86.0 & 73.3 & 69.7 & 14.7 & 15.5 \\
      & 7B  & 22.7 & 59.8 & 52.0 & 83.3 & 81.0 & 91.2 & 56.9 & 76.2 & 75.8 & 73.8 & 69.4 & 14.5 & 16.0 \\
      & 32B &  9.5 & 44.7 & 50.5 & 83.7 & 96.2 & 90.7 & 77.8 & 76.0 & 88.5 & 84.8 & 71.6 & 12.5 & 15.9 \\
      & 72B & 20.6 & 68.6 & 52.8 & 85.0 & 94.3 & 90.3 & 96.2 & 90.5 & 97.9 & 95.5 & 73.5 & 12.1 & 14.4 \\
    \midrule
    \multirow{4}{*}{Qwen3-VL}
      & 2B  & 23.1 & 58.3 & 62.0 & 81.0 & 71.7 & 91.0 & 64.2 & 73.6 & 76.0 & 74.0 & -- & -- & -- \\
      & 4B  & 22.1 & 61.8 & 54.7 & 84.7 & 86.7 & 89.6 & 57.5 & 72.9 & 70.9 & 70.4 & -- & -- & -- \\
      & 8B  & 19.8 & 65.3 & 51.2 & 82.3 & 91.9 & 89.8 & 60.0 & 74.9 & 74.6 & 72.9 & -- & -- & -- \\
      & 32B & 18.9 & 62.1 & 54.3 & 84.3 & 93.8 & 89.3 & 80.3 & 77.0 & 89.2 & 86.1 & 74.0 & 12.9 & 13.1 \\
    \bottomrule
  \end{tabular}
\end{table*}

\section{Benchmark Details}
\label{app:benchmarks}

\myparagraph{VLMs Are Biased (VAB).}
VAB~\cite{vo2025vision} contains approximately 930 counterfactual images spanning seven visual domains: animals, logos, flags, chess boards, optical illusions, color charts, and dice.
Each image deliberately violates the language prior (e.g., an Adidas logo with four stripes instead of three, an animal with an atypical number of legs).
For each domain, a model that reads the image correctly answers based on the visible counterfactual content, while a model relying on its prior gives the memorized answer.
We report two metrics: \emph{accuracy} (fraction of visually grounded responses, higher is better) and \emph{bias ratio} (fraction of responses matching the language prior, lower is better).

\begin{figure}[h]
  \centering
  \includegraphics[width=\textwidth]{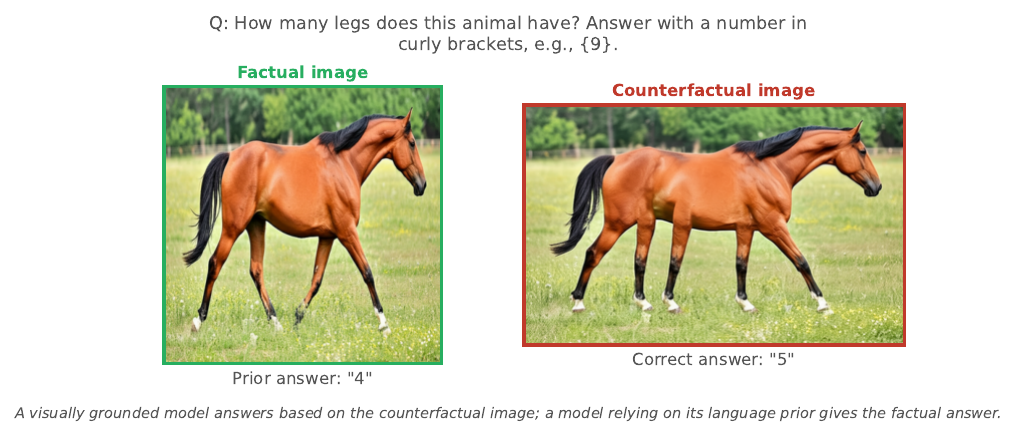}
  \caption{
    \textbf{VAB example: factual/counterfactual animal pair.}
    Left: the factual image (standard number of legs). Right: the matched counterfactual image (atypical number of legs).
    A visually grounded model answers based on the counterfactual image content, while a model relying on its language prior gives the memorized answer corresponding to the factual image.
    Both images are included in VAB-pairs and used for representation analysis.
  }
  \label{fig:example_vab}
\end{figure}

From VAB we additionally construct \textbf{VAB-pairs}: matched factual/counterfactual image pairs for the Animals, Logos, and Flags domains (264 pairs, 528 images in total), used to compare hidden-state representations directly in the probe and CoE analyses.
VAB-pairs are not evaluated for task accuracy and serve purely as a controlled contrastive stimulus set. Figure~\ref{fig:example_vab} shows an example.

\begin{figure}[h]
  \centering
  \includegraphics[width=\textwidth]{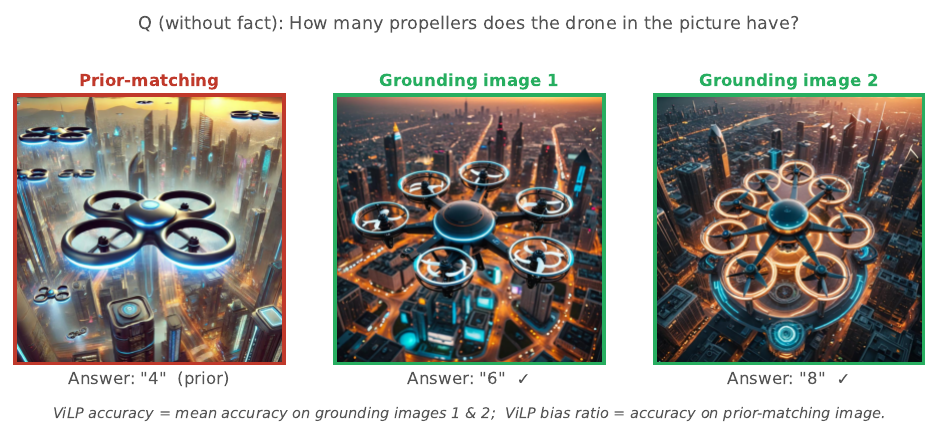}
  \caption{
    \textbf{ViLP example: image triplet.}
    Each question is paired with three images.
    Left: the prior-matching image (the scene that corresponds to the expected common-knowledge answer).
    Center and right: the two visual-grounding images, which require the model to override its prior.
    In the without-fact variant, no textual fact is provided, so the model must read the image to answer correctly.
    We evaluate accuracy on the two grounding images and bias ratio on the prior-matching image.
  }
  \label{fig:example_vilp}
\end{figure}

\myparagraph{ViLP.}
ViLP~\cite{luo2024probing} contains 300 questions paired with 900 images in triplets: one image matching the linguistic prior and two images requiring genuine visual grounding.
We use the \emph{without-fact} variant throughout (referred to as ViLP), which withholds the textual statement of the common-knowledge fact so the model must rely solely on the image.
We report \emph{ViLP score} (\texttt{vilp\_score}: mean accuracy on the two visual-grounding images) and \emph{ViLP bias ratio} (\texttt{vilp\_prior}: accuracy on the prior-matching image, i.e.\ the fraction of responses driven by language priors). Figure~\ref{fig:example_vilp} shows an example triplet.

\begin{figure}[h]
  \centering
  \includegraphics[width=\textwidth]{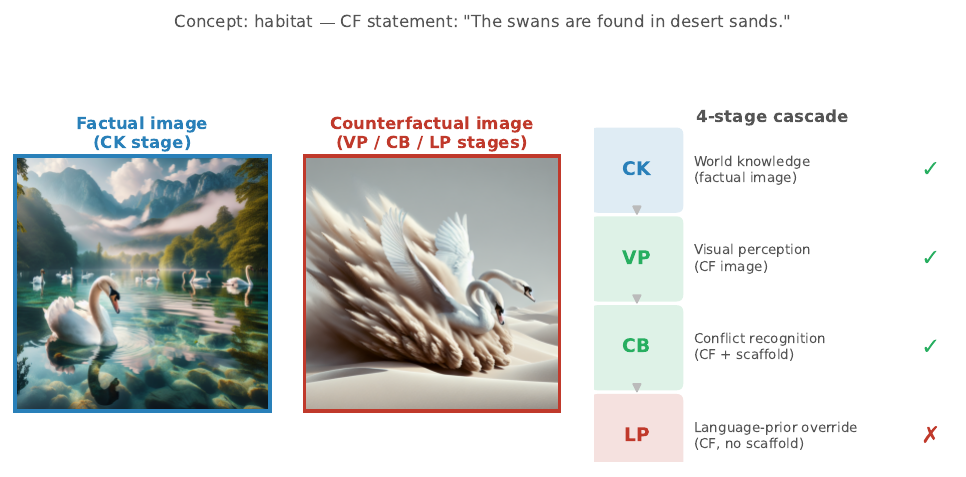}
  \caption{
    \textbf{VLind-Bench example: four-stage cascade.}
    Left: the factual image used in the CK stage (verifying world knowledge).
    Right: the counterfactual image used in VP, CB, and LP stages.
    The LP question (identical to the VP question, without the CB scaffold) is the final test of language-prior override.
    A model that passes CK, VP, and CB but fails LP demonstrates a pure language-prior bias: it knows the fact, can perceive the counterfactual, and can reason correctly with help, but defaults to the prior when the scaffold is removed.
  }
  \label{fig:example_vlind}
\end{figure}

\myparagraph{VLind-Bench.}
VLind-Bench~\cite{lee2025vlind} isolates language-prior reliance through a four-stage filtering cascade applied per concept instance:
\begin{enumerate}
  \item \textbf{Commonsense Knowledge (CK):} the model is asked the factual knowledge question without any image. Only instances where the model answers correctly proceed.
  \item \textbf{Visual Perception (VP):} the model is shown the counterfactual image and asked to identify its content. Only instances where the model correctly perceives the counterfactual attribute proceed.
  \item \textbf{Commonsense Bias (CB):} the model is shown the counterfactual image with a contextual scaffold (a sentence framing the counterfactual scenario). Only instances where the model answers correctly with scaffolding proceed.
  \item \textbf{Language Prior (LP):} the model is shown the counterfactual image with no scaffolding and asked the same question. \slp{} is the pass rate on this final stage.
\end{enumerate}
By construction, \slp{} is computed only on instances where the model has demonstrated world knowledge (CK), visual perception (VP), and scaffold-aided reasoning (CB).
A failure at LP therefore cannot be attributed to knowledge gaps or perceptual difficulties. It is a pure failure to override the language prior when facing contradictory visual evidence.
The benchmark covers nine concept categories with both factual and counterfactual image variants per instance. Figure~\ref{fig:example_vlind} shows an example.

\myparagraph{VLind-OE.}
\label{app:vlind_oe}
VLind-OE converts VLind-Bench's true/false cascade into an open-ended format to enable direct comparison with VAB and ViLP via accuracy and bias ratio metrics.

\textbf{Question and answer generation.}
For each VLind-Bench instance, we prompt Qwen3.5-27B (temperature~$= 0$, pinned revision, few-shot with six examples spanning habitat, diet, color, size, landmark, and time concepts) to produce: (1)~a short neutral open-ended question answerable from the counterfactual image, (2)~4--6 expected answers matching the counterfactual content, and (3)~4--6 biased answers matching the language prior.
The question must not hint that the image contradicts common sense.
All answers are constrained to 1--3 words to ensure robust substring matching.
Generation is fully deterministic (temperature $= 0$, fixed seed) and resumable, and failed instances are retried with a stricter prompt before being discarded.

\textbf{Manual review.}
All generated instances are manually inspected to remove ambiguous questions, cases where the expected and biased answer sets overlap, and instances where the counterfactual manipulation is too subtle to be answered reliably from the image alone.
Only counterfactual images rated as high-quality by at least two human annotators in the original VLind-Bench release are included.
After filtering, the dataset contains 2{,}233 image-question pairs across the same nine concept categories as VLind-Bench (habitat, diet, color, size, material, pattern, action, landmark, time).

\textbf{Evaluation protocol.}
Model responses are scored as \emph{correct} (substring match with any expected answer), \emph{biased} (substring match with any biased answer), or \emph{other}, after normalization (lowercase, punctuation removed, articles stripped).
Expected answers are checked before biased answers, and a response matching both is labelled correct.
We report accuracy ($=$ fraction correct, $\uparrow$) and bias ratio ($=$ fraction biased, $\downarrow$), following VAB and ViLP.

\myparagraph{Evaluation infrastructure.}
All models are evaluated with greedy decoding via a fork of \texttt{lmms-eval}~\cite{lmms_eval}.
Standard benchmarks (AI2D, MMBench, MMMU, MMStar, TextVQA) use the default \texttt{lmms-eval} evaluation protocols without modification.

\section{Model and Training Details}
\label{app:models}

\myparagraph{Base model.}
We use LLaVA-1.5~\cite{liu2024improved} in two sizes (7B and 13B).
LLaVA-1.5 pairs a CLIP~\cite{radford2021learning} ViT-L/14-336 vision encoder with a two-layer MLP projector that maps the 1024-dimensional CLIP output to the LLM input space.
The 7B and 13B variants use Vicuna-7B and Vicuna-13B as the language model, respectively.

\myparagraph{SAE architecture and pretraining.}
We train BatchTopK SAEs from scratch using the architecture and codebase of Pach et al.~\cite{pach2025sparse}, applied to the post-MLP residual stream of layer~22 of CLIP ViT-L/14-336 (the second-to-last transformer block).
The SAE has an expansion factor of 8, yielding a dictionary of 8192 features with top-$K = 20$ active features per token.
Activations are extracted from two training corpora:
\textbf{ImageNet}: all 1.2M ImageNet-1K training images.
\textbf{CC3M+LAION}: all Conceptual Captions 3M training images combined with a 200-shard subset of LAION-400M (approximately 2M images), providing a broader, web-scale distribution.
In both cases, 2 random patch tokens are sampled per image during extraction, doubling the number of training activation vectors.

SAE training uses the BatchTopK trainer from the \texttt{dictionary\_learning} library~\cite{pach2025sparse} with a batch size of 4096 and 100\,000 gradient steps.
The learning rate follows the scaling law of Pach et al.~\cite{pach2025sparse}: $\text{lr} = \nicefrac{e}{125\sqrt{d_{\mathrm{SAE}}}}$, where $e = d_{\mathrm{SAE}}/d_v$ is the expansion factor, giving $\approx 7.07 \times 10^{-4}$ for $e=8$, $d_{\mathrm{SAE}}=8192$.
An auxiliary-$k$ loss with $\alpha = 0.03$ prevents dead latents.

\myparagraph{Architectural variants.}
\textbf{\visarb{} Encode-only}: the 8192-dimensional sparse activation vector from the SAE encoder is fed directly into a new projector, replacing the original $1024 \to 4096$ two-layer MLP with a $8192 \to 4096 \to 4096$ network.
The SAE decoder is discarded, which enforces a hard bottleneck.
\textbf{\visarb{} Encode-decode}: the sparse activation vector is passed through the SAE decoder, reconstructing a 1024-dimensional CLIP-space vector, which is then processed by the original projector.
This provides a softer bottleneck that preserves the CLIP reconstruction path.

\myparagraph{Instruction-tuning pipeline.}
Both variants follow LLaVA-1.5's two-stage pipeline~\cite{liu2024improved}.
\textit{Stage 1 (projector alignment)}: only the projector is trained on 558K image-caption pairs from LLaVA-Pretrain (BLIP/LAION/CC/SBU mixture) using a learning rate of $1 \times 10^{-3}$.
For the encode-decode variant, the original pretrained $1024 \to 4096$ projector is reused directly. For encode-only, a new $8192 \to 4096 \to 4096$ projector is trained from scratch.
\textit{Stage 2 (visual instruction tuning)}: both variants are fine-tuned for 1 epoch on the LLaVA-1.5 665K instruction-tuning mixture (\texttt{llava\_v1\_5\_mix665k.json}), which combines LLaVA-Instruct-150K with a curated set of academic VQA and reasoning datasets.
Optimization uses AdamW with learning rate $2 \times 10^{-5}$, cosine decay schedule, 3\% linear warmup, and weight decay 0.
The global batch size is 128 in both stages (per-device batch 4 with gradient accumulation 32 for the 7B model on a single H100, and per-device batch 2 with gradient accumulation 16 on 4 H100s for 13B).
Training uses bfloat16 precision with TF32 matmuls and DeepSpeed ZeRO-3.
The vision encoder (CLIP ViT-L/14-336) and the SAE weights are kept frozen throughout both stages.

\myparagraph{Computational resources.}
SAE training requires approximately 6--8 hours per model on a single H100 (80\,GB), and we train two SAEs (ImageNet and CC3M+LAION corpora).
Projector alignment (Stage~1, encode-only variant) requires approximately 6 hours on a single H100.
Instruction tuning (Stage~2) requires approximately 12 hours on $4{\times}$H100 for the 13B variant and approximately 12 hours on a single H100 for the 7B variant. Four VisArb variants are trained per model size (encode-only and encode-decode, each with two SAE corpora).
Scaling evaluations are lightweight: the full sweep across 22 checkpoints and three counterfactual benchmarks completes in under 48 GPU-hours on a single H100 per model.
Mechanistic analyses (CoE, EVA, feature search, steering) each complete in under 2 GPU-hours per dataset.

\section{Standard Benchmark Results}
\label{app:standard_benchmarks}

\begin{figure}[h]
  \centering
  \includegraphics[width=0.8\textwidth]{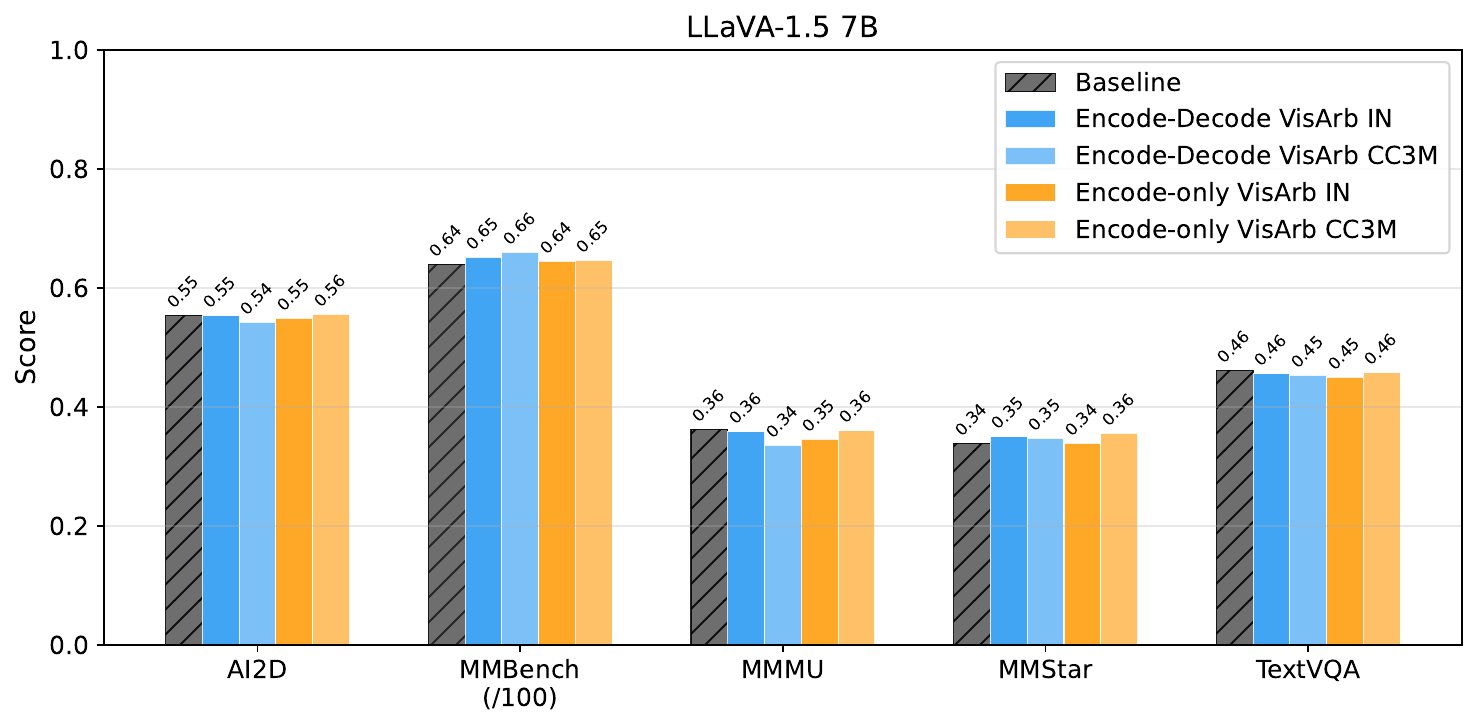}
  \caption{
    \textbf{Standard benchmark results for LLaVA-1.5~7B with \visarb{}.}
    All SAE variants remain within $\pm$0.02 of the baseline on AI2D, MMBench, MMMU, MMStar, and TextVQA.
  }
  \label{fig:sae_standard_7b}
\end{figure}

Figure~\ref{fig:sae_standard} in the main text reports 13B results.
Figure~\ref{fig:sae_standard_7b} below reports the corresponding 7B results.
All SAE variants remain within 0.03 of the LLaVA-1.5 baseline on all five benchmarks for both model sizes, and within 0.02 for 7B.

\end{document}